\documentclass[10pt,twocolumn,letterpaper]{article}

\newif\ifarxiv
\arxivtrue
\ifarxiv
  \usepackage[pagenumbers]{cvpr} %
\else
  \usepackage[review]{cvpr}      %
\fi
\ifarxiv
\makeatletter
\patchcmd{\@maketitle}{\vskip .375in}{\vskip 0.15in}{}{}    %
\patchcmd{\@maketitle}{\vspace*{24pt}}{\vspace*{6pt}}{}{}   %
\patchcmd{\@maketitle}{\vspace*{12pt}}{\vspace*{-6pt}}{}{}  %
\makeatother
\fi

\definecolor{fgOrange}{HTML}{F16B46}
\definecolor{fgBlue}{HTML}{63A4BC}
\definecolor{fgGreen}{HTML}{3DAC91}
\definecolor{fgYellow}{HTML}{DBB154}
\definecolor{fgPink}{HTML}{E0A5CF}
\definecolor{fgBrick}{HTML}{A7625A}
\definecolor{fgKhaki}{HTML}{8D8465}
\definecolor{fgInk}{HTML}{180102}
\definecolor{fgUmber}{HTML}{473E31}
\definecolor{fgTaupe}{HTML}{938A7D}
\definecolor{fgSand}{HTML}{ECE4D7}
\definecolor{fgCream}{HTML}{F8F0E3}

\colorlet{themePrimary}{fgOrange}
\colorlet{themeSecondary}{fgBlue}
\colorlet{themeTertiary}{fgGreen}
\colorlet{themeText}{fgInk}
\colorlet{themeTextMuted}{fgUmber}
\colorlet{themeBorder}{fgTaupe}
\colorlet{themeSurface}{fgCream}

\newif\ifshowcomments
\showcommentstrue

\colorlet{omarColor}{fgOrange!75!black}
\colorlet{lucaColor}{fgBlue!75!black}
\colorlet{rajeshColor}{fgPink!55!black}
\colorlet{agentColor}{fgGreen!70!black}

\makeatletter
\ifshowcomments
  \DeclareRobustCommand{\authorcomment}[3]{{\color{#1}\textbf{[#2:}~#3\textbf{]}}}
  
  \DeclareRobustCommand{\TODO}[1]{\textbf{\color{red}[TODO: #1]}}
\else
  \DeclareRobustCommand{\authorcomment}[3]{\@bsphack\@esphack}
  
  \DeclareRobustCommand{\TODO}[1]{\@bsphack\@esphack}
\fi
\makeatother

\graphicspath{{figures/}}

\colorlet{rankFirst}{fgGreen!40}
\colorlet{rankSecond}{fgYellow!45}
\colorlet{rankThird}{fgOrange!35}
\newcommand{\first}[1]{\cellcolor{rankFirst}#1}
\newcommand{\second}[1]{\cellcolor{rankSecond}#1}
\newcommand{\third}[1]{\cellcolor{rankThird}#1}

\usepackage{array}
\usepackage{colortbl}

\newcommand{\method}{{FreeGround}\xspace}
\newcommand{\dataset}{{FreeGroundQA}\xspace}
\newcommand{\testset}{{FreeGroundQA-test}\xspace}
\newcommand{\engkit}{{FreeGroundKit}\xspace}
\newcommand{\engpipe}{\engkit{} Pipeline\xspace}

\definecolor{cvprblue}{rgb}{0.21,0.49,0.74}
\usepackage[pagebackref,breaklinks,colorlinks,allcolors=cvprblue]{hyperref}
\usepackage{xspace}
\def\confName{CVPR}
\def\confYear{2027}
\usepackage{mathrsfs}
\newcommand{\Ddataset}{\mathscr{D}}
\newcommand{\myParagraph}[1]{{\bf #1.}}
\newcommand{\papertitle}{FreeGround: Unifying 3D Free-Space and Object Grounding \\ with Gaussian Mixture Models}
\title{\papertitle\ifarxiv\\[1mm]{\large\href{https://freeground.github.io}{\textcolor{fgPink}{freeground.github.io}}}\fi}
\renewcommand{\thetitle}{\papertitle}

\author{
\href{https://oasisartisan.github.io}{\textcolor{black}{Omar Alama}}$^{1,2}$ \quad
Rajesh Padgilwar$^{2}$ \quad
\href{https://kileb016.github.io/}{\textcolor{black}{Anthony Tan}}$^{1}$\\
Omid Alizadeh$^{2}$ \quad
\href{https://www.ri.cmu.edu/ri-faculty/sebastian-scherer/}{\textcolor{black}{Sebastian Scherer}}$^{1}$ \quad
\href{https://lucacarlone.mit.edu}{\textcolor{black}{Luca Carlone}}$^{2,3}$\\[1mm]
$^{1}$Carnegie Mellon University \quad
$^{2}$Amazon \quad
$^{3}$Massachusetts Institute of Technology
}

\begin{document}
\twocolumn[{%
\renewcommand\twocolumn[1][]{#1}%
\maketitle
\begin{center}
  \captionsetup{type=figure}
  \includegraphics[width=0.94\textwidth,trim={0mm 0mm 0mm 1mm},clip]{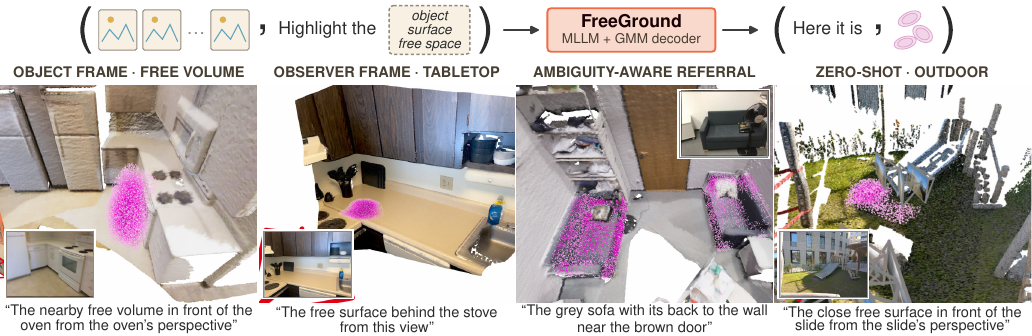}
\captionof{figure}{ 
We propose \method, a unified multi-modal large language model that, given a set of images, can ground a natural-language expression into a 3D distribution. \method is the first model to ground 3D free space (including both 3D volumes and surfaces), while achieving state-of-the-art performance in object grounding and surpassing specialized methods trained at $\sim10\times$ resolutions in 2D pointing. 
The method is able to reason about free space both (a) in the object frame as well as (b) in the observer frame, (c) it returns multi-modal distributions when the referring expression is ambiguous, and (d) exhibits zero-shot transfer to outdoor environments.
}
  \label{fig:teaser}
\end{center}%
}]

\begin{abstract}
Grounding natural language in 3D space is a key enabler for embodied intelligence, augmented reality, and other computer vision applications. Yet 3D grounding methods mostly focus on objects, and fail to ground free space and surfaces (e.g., ``the space behind the sofa''), which are crucial for search, cleaning, and object placement tasks. The few methods for free-space grounding predict points in a single image, thus failing to reason beyond occlusions. %
We present \emph{\method}, a multi-modal large language model that unifies grounding of free space, surfaces, and objects in 3D from multi-view images, by predicting a 3D Gaussian mixture density over the scene. 
To train \method, we build a scalable data generation pipeline over annotated 3D scans and create a dataset of 3.2M question-density pairs. 
In extensive experiments, we show that \method provides a unified solution for 3D free-space grounding, object grounding, and 2D pointing.
On 3D free-space grounding, \method outperforms strong agentic methods by +22\%. It also reaches 63.5 Acc@0.25 on ScanRefer without object proposals, a new state of the art among RGB-only methods.

\end{abstract}

\section{Introduction}
\label{sec:intro}

Embodied intelligence needs to understand the structure of free space as much as it needs to reason about objects. A robot asked to search for a phone behind the sofa, clean between the sink and the oven, or stand under the painting must not only localize entities but also model their intrinsic orientations and the spaces surrounding them. Yet most 3D grounding methods in the literature address only the problem of identifying objects~\cite{chen2020scanrefer,achlioptas2020referit3d,zheng2025vgllm,jain2025univlg} and neglect reasoning about free volumes and surfaces. Recent works targeting the latter operate on single views and often output discrete points on visible surfaces~\cite{yuan2024robopoint,song2025robospatial,zhou2025roborefer,zhu2026spatialpoint}, but cannot (1) reason beyond occlusion, (2) capture the full region needed for coverage tasks such as search or cleaning, (3) aggregate evidence across views for full 3D scene understanding, or (4) capture uncertainty given an ambiguous prompt. We argue that unified grounding should predict where a query holds rather than which object it names. \emph{A continuous density over 3D space can ground free space, surfaces, and objects alike, and its spread captures the ambiguity of a query.} Building on this insight, we propose \method, a unified grounding model that grounds a language query and a set of images to a 3D distribution.

\method is a multimodal large language model (MLLM) that predicts a grounding token whose embedding is decoded into a 3D mixture of Gaussians, describing arbitrary multimodal distributions in both free and occupied space while staying lighter than an equivalent voxel-based representation. Our training recipe lets \method degrade gracefully given an ambiguous query (e.g., ``the space behind the chair'' in a scene with multiple chairs), capturing the full distribution that may satisfy the query. Our all-relative parameterization makes \method agnostic to scene scale, and it qualitatively transfers zero-shot to outdoor settings~\cite{schops2017eth3d} despite its indoor-centric training (\cref{fig:teaser}).

To train \method for 3D free-space grounding, we build a scalable data generation pipeline, \engkit, and create a large training dataset, \dataset, and a curated test set, \testset. We evaluate \method extensively and show that it outperforms frontier agents on 3D free-space grounding by 22 points and sets a new state of the art among multi-view RGB-only methods on 3D object referring, with gains of 10.4 and 14.4 points on ScanRefer. Further, our unified architecture makes \method highly competitive in 2D pointing, beating specialized baselines at our 0.25 MP training resolution and remaining competitive beyond it. Our contributions are:
\begin{itemize}
   \item \emph{\method}, the first model that can ground natural language, referring to 3D free space and objects alike, to a continuous 3D density over full multi-view scenes. 
   
  \item \emph{\engkit}, a scalable pipeline that turns annotated 3D scans into free-space and object grounding questions with density targets informed by cognitive science models. We use \engkit to generate \emph{\dataset}, a training dataset with 3.2M question-density pairs over 1,182 indoor and 130 tabletop scenes, and \emph{\testset}, a manually curated test set. %

  \item Extensive evaluations across 3D free-space grounding, 3D object referring, and 2D pointing, showing that a single model achieves strong performance across all settings.
\end{itemize}

\section{Related Works}
\label{sec:related_works}

\subsection{MLLM Spatial Understanding}
\label{sec:rw_spatial}
Despite the wide success of {generalist MLLMs} \cite{liu2023visual, deitke2025molmo, bai2025qwen3vl, grattafiori2024llama, openai2025gpt5, comanici2025gemini} in a variety of vision and language tasks, most models suffer from weak spatial understanding~\cite{yang2025thinking, zhang2026theory}, and even newer models (e.g., GPT6-Astra) still fall short in 3D multi-view settings (\cref{sec:results_3d_freespace}).
Works addressing this gap encode 3D scenes in engineered scene graphs that MLLMs can consume as text \cite{gu2024conceptgraphs, gorlo2026describe, chang2023context}, use such graphs to generate spatial data for fine-tuning \cite{chen2024spatialvlm, cheng2024spatialrgpt, cai2025spatialbot, daxberger2025mmspatial, zhou2025roborefer, deng2026internspatial, liang2026hispatial}, equip MLLMs with spatial tools, either zero-shot \cite{suris2023vipergpt, gupta2023visprog, yang2024llmgrounder, yuan2024zsvg3d, he2024llmtpc, ma2024spatialpin, marsili2025vadar, li2025seeground, linok2025bbq, chen2026gca, zantout2025sort3d, mi2025lasp, jahangard2025neurosymbolic, luo2026pyspatial, bharadwaj2026flame3d} or with RL fine-tuning \cite{hu2024visual, chen2026spacetools}, incorporate spatial understanding from geometric foundation models (e.g., VGGT~\cite{wang2025vggt}) \cite{wu2025spatialmllm, liu2026memory, zheng2025vgllm, fan2026vlm3r}, or feed the MLLM depth \cite{cheng2024spatialrgpt, cai2025spatialbot, daxberger2025mmspatial, zhou2025roborefer, huang20253dr1} or 3D positions, either as point clouds or as positional encodings on image tokens \cite{hong20233dllm, wang2025spatial3dllm, mao2025spatiallm, hu20253dllmmem, zhu2025llava3d, zhou2026llava4d, cheng2026sr3d, lin2026qwen3d}. Others co-train with geometric tasks such as depth, pose, or surface normal estimation \cite{hu2026g2vlm, zhang2025cooper, liu2026ssrl, li2026perceptio}, or reason at test time by generating explicit reasoning chains and mental spatial maps before answering \cite{wang2026mindcube, yang2025thinking}. These works mainly advance 3D question answering and object grounding, but none tackles 3D free space grounding or describes grounding uncertainty.

\subsection{MLLM Language Grounding}
\label{sec:rw_grounding}
Generalist models for \emph{image-space (2D) grounding} encode the grounding geometry (e.g., a point or box) as text and learn it through next-token prediction without architectural changes \cite{deitke2025molmo, bai2025qwen3vl}. This works for coarse 2D grounding given abundant data, but it lacks geometric supervision, as a slightly wrong box can incur the same loss as a distant one \cite{zhang2024nextchat, wang2025softlabel, zausinger2025regress}, and autoregressive decoding becomes impractical for finer-grained representations beyond points or boxes. 
Some methods therefore discretize space, often into a 2D grid, with a special token per cell \cite{peng2024kosmos2, xiao2024florence2, beyer2024paligemma}. Others predict special grounding tokens whose embeddings are either decoded into boxes or masks \cite{lai2024lisa, rasheed2024glamm, zhang2024nextchat, wu2024visionllmv2} or used to select the image tokens that make up the mask \cite{clark2026molmopoint}.
\emph{3D grounding} is more challenging, as it requires multi-view association and 3D geometry estimation. Many works still generate 3D box coordinates as text, often in a selected view's frame, while fusing geometric foundation model features to address these challenges \cite{zheng2025vgllm, linghu20263drft, zhang2026gapmllm, zheng2026reg3d}. Others avoid coordinates entirely, either lifting encoded 2D tokens into 3D with ground-truth geometry
\cite{zhu2025llava3d, lin2026qwen3d}, or training the model to select among object proposals \cite{zheng2025video3dllm, qi2026gpt4scene, wang2025ross3d, huang20253drs, xu2026s2mllm, huang2026chatscenepp, zhang2026smartmage}. These two paradigms cannot represent free space by construction, while coordinate generation remains slow and limited to discrete representations. 
In contrast, we use a special token to select 2D latent patches that are decoded into a 3D Gaussian mixture model, representing occupied and free space with uncertainty, without autoregressive decoding.

\subsection{Free-Space Grounding}
\label{sec:rw_freespace}

Free-space grounding has recently been studied in the context of \emph{2D single-view pointing}, with RoboPoint~\cite{yuan2024robopoint}, RoboSpatial~\cite{song2025robospatial}, and RoboRefer~\cite{zhou2025roborefer} contributing benchmarks and training data, and subsequent MLLMs adding such pointing to their training \cite{baairobobrain2025, yuan2026embodiedr1, team2025geminirobotics, bai2025qwen3vl}. 
Few works have attempted to model uncertainty in 2D free-space grounding~\cite{mees2020spatialrelnet, kim2024lingospace, shao2026robomap}.
However, single-view 2D pointing fails to incorporate multi-view cues into a consistent prediction, is limited to unoccluded surfaces, and cannot describe free volumes.
In \emph{3D}, free-space grounding remains largely unexplored. Anywhere3D~\cite{wang2025anywhere3d} benchmarks placements of hypothetical objects with given dimensions using human-annotated 3D boxes, on which both frontier MLLMs and 3D specialists struggle, but proposes no model. PlaceIt3D~\cite{abdelreheem2025placeit3d} trains a point-cloud 3D-LLM to place a given asset on the surfaces of a reconstructed scene. Rather than placing a known object, we ground the region that satisfies a query's spatial and semantic constraints, which can enable a broader set of applications in addition to placement, such as search, inspection, and cleaning.

\section{Unifying Grounding Under One Model}
\label{sec:architecture}

\begin{figure*}[t]
  \centering
  \includegraphics[width=1.0\textwidth]{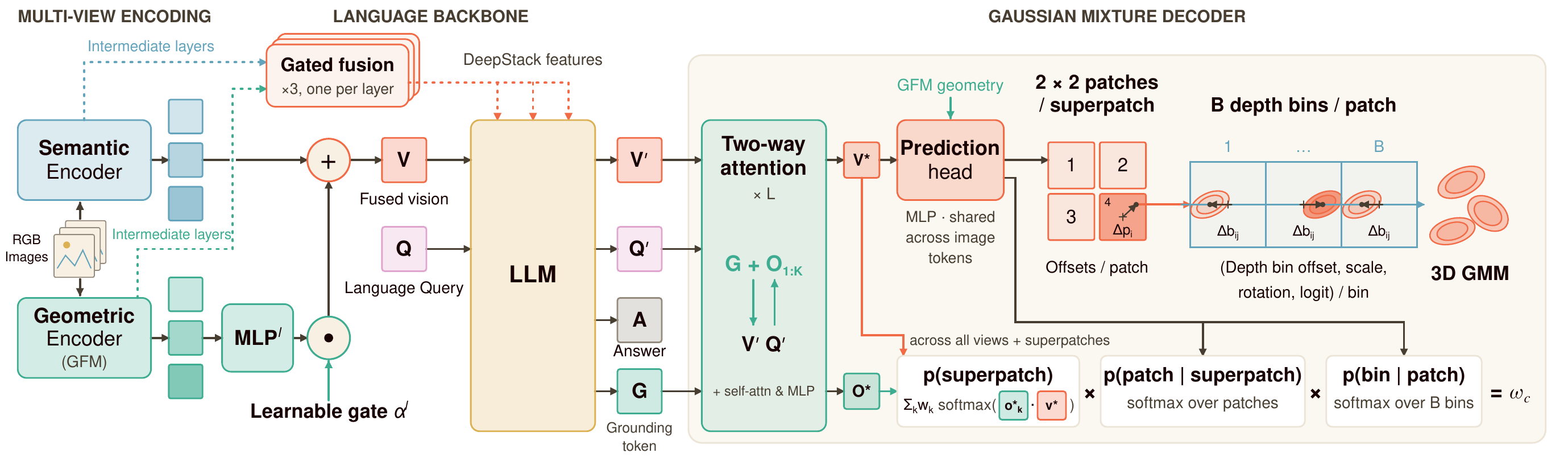}
  \caption{\textbf{\method Architecture.} A semantic encoder and a frozen geometric foundation model (GFM) encode every view, and learnable gates fuse GFM features into the visual tokens $V$ and the DeepStack features. The LLM reads the fused visual tokens and the query $Q$, answers in text $A$, and emits a grounding token $G$. In the decoder, two-way attention refines $G$, $K$ learned proposals $O_{1:K}$, and the tokens $V'$ and $Q'$. A shared head, anchored by the GFM's estimated geometry, predicts patch offsets and $B=4$ depth bins per patch for every superpatch. Each component's weight factors into superpatch, patch, and bin probabilities. Every predicted parameter is relative to its anchors, so the decoder is independent of scene scale and image resolution.}
  \label{fig:architecture}
\end{figure*}

\subsection{Problem Formulation}
\label{sec:problem_formulation}
We define \textbf{unified and continuous 3D space language grounding} as modeling the conditional density $p(\mathbf{x} \mid \mathcal{E}, Q)$ over both occupied and free 3D space, $\mathbf{x} \in \mathbb{R}^3$, given 
 the available scene evidence $\mathcal{E}$, and 
 a query $Q = (q_{1:M}, F)$, consisting of $M$ natural language tokens and an optional observer viewpoint $F$.
The conditional density places its mass wherever the query is satisfied.  We consider the supervised setting: given a dataset $\Ddataset$ (\cref{sec:datapipeline}) of scene evidence, queries, and target densities $(\mathcal{E}, Q, p)$, we learn a model $f_\theta$ with parameters $\theta$ that maps $(\mathcal{E}, Q)$ to a predicted density $\hat{p}_\theta(\mathbf{x} \mid \mathcal{E}, Q)$ by minimizing a divergence $D$ between the target and predicted densities:
\begin{equation}
  \theta^{*} = \arg\min_{\theta} \; \frac{1}{|\Ddataset|} \sum_{(\mathcal{E}, Q, p) \in \Ddataset} D\!\left( p(\mathbf{x}) \,\middle\|\, \hat{p}_\theta(\mathbf{x} \mid \mathcal{E}, Q) \right).
  \label{eq:objective}
\end{equation}

\myParagraph{Problem instantiation} We instantiate $\mathcal{E}$ with the cheapest and most widely available evidence: a set of RGB images $\mathcal{E} = \{I_n\}_{n=1}^{N}$, where each $I_n \in \mathbb{R}^{H_n \times W_n \times 3}$. 
For observer-relative queries, we specify $F$ by marking one image $I_r \in \mathcal{E}$ as the observer's view; all other queries need no reference. We express $\mathbf{x}$ in a metric frame anchored to the input views. Regarding the output, $f_\theta$ predicts a Gaussian mixture model (GMM):
\begin{equation}
  \hat{p}_\theta(\mathbf{x} \mid \mathcal{E}, Q) = \sum_{c} \omega_c \, \mathcal{N}\!\left(\mathbf{x};\, \boldsymbol{\mu}_c, \boldsymbol{\Sigma}_c\right).
  \label{eq:gmm}
\end{equation} With sufficiently many components, GMMs can approximate any continuous density to arbitrary accuracy~\cite{bishop2006prml}, allowing them to represent volumes, surfaces, and objects and to resolve ambiguous queries with multiple modes.

\subsection{Backbone}
\label{sec:arch_backbone}

Following prior 3D grounding works~\cite{zheng2025vgllm, zheng2025video3dllm, zhu2025llava3d}, our backbone is a generalist MLLM, Qwen3-VL~\cite{bai2025qwen3vl} (\cref{fig:architecture}), which lets us parse complex spatial queries in natural language. The model's semantic vision encoder projects each $2 \times 2$ block of patch features into one visual token covering a \emph{superpatch}, and DeepStack~\cite{meng2024deepstack} adds projected features from intermediate encoder layers to the visual tokens of the first LLM layers, so visual information enters the LLM through several paths. We make attention among visual tokens bidirectional~\cite{clark2026molmo2, lin2026qwen3d}, so every view attends to all others regardless of order, while text tokens remain causal. To provide the geometric understanding that 3D grounding requires, we fuse features of a frozen geometric foundation model (GFM)~\cite{wu2025spatialmllm, zheng2025vgllm, fan2026vlm3r, zhang2026gapmllm} into each visual path $l$ of our backbone, the encoder output and each DeepStack layer, taking each from a GFM layer of similar relative depth:
\begin{equation}
  \tilde{\mathbf{v}}^{l}_{n,t} = \mathbf{v}^{l}_{n,t} + \boldsymbol{\alpha}^{l} \odot \mathrm{MLP}^{l}\!\left(\mathbf{f}^{l}_{n,t}\right),
  \label{eq:fusion}
\end{equation}
where $\mathbf{v}^{l}_{n,t}$ is visual token $t$ of view $n$, $\mathbf{f}^{l}_{n,t}$ stacks the features of its $2 \times 2$ GFM patches, and the per-channel gate $\boldsymbol{\alpha}^{l}$, applied element-wise ($\odot$), starts at zero so training begins from the unmodified MLLM. The GFM's estimated depth, intrinsics, and poses also anchor our decoder (\cref{sec:decoder}).

\subsection{Gaussian Mixture Decoding}
\label{sec:decoder}
Our decoder rests on two insights inspired by pixel-aligned~\cite{charatan2024pixelsplat} 3D Gaussian Splatting (3DGS)~\cite{kerbl20233dgs}. (i) We anchor every Gaussian to a patch ray and the GFM's depth to avoid the poor local minima of free 3D regression, while depth bins around the depth anchor keep free and occluded space within reach. (ii) We predict every parameter relative to an anchor, making the decoder independent of scene scale and image resolution and keeping each Gaussian on the pixels it came from, regardless of errors in the estimated intrinsics.

\begin{figure}[t]
  \centering
  \resizebox{\linewidth}{!}{\includegraphics{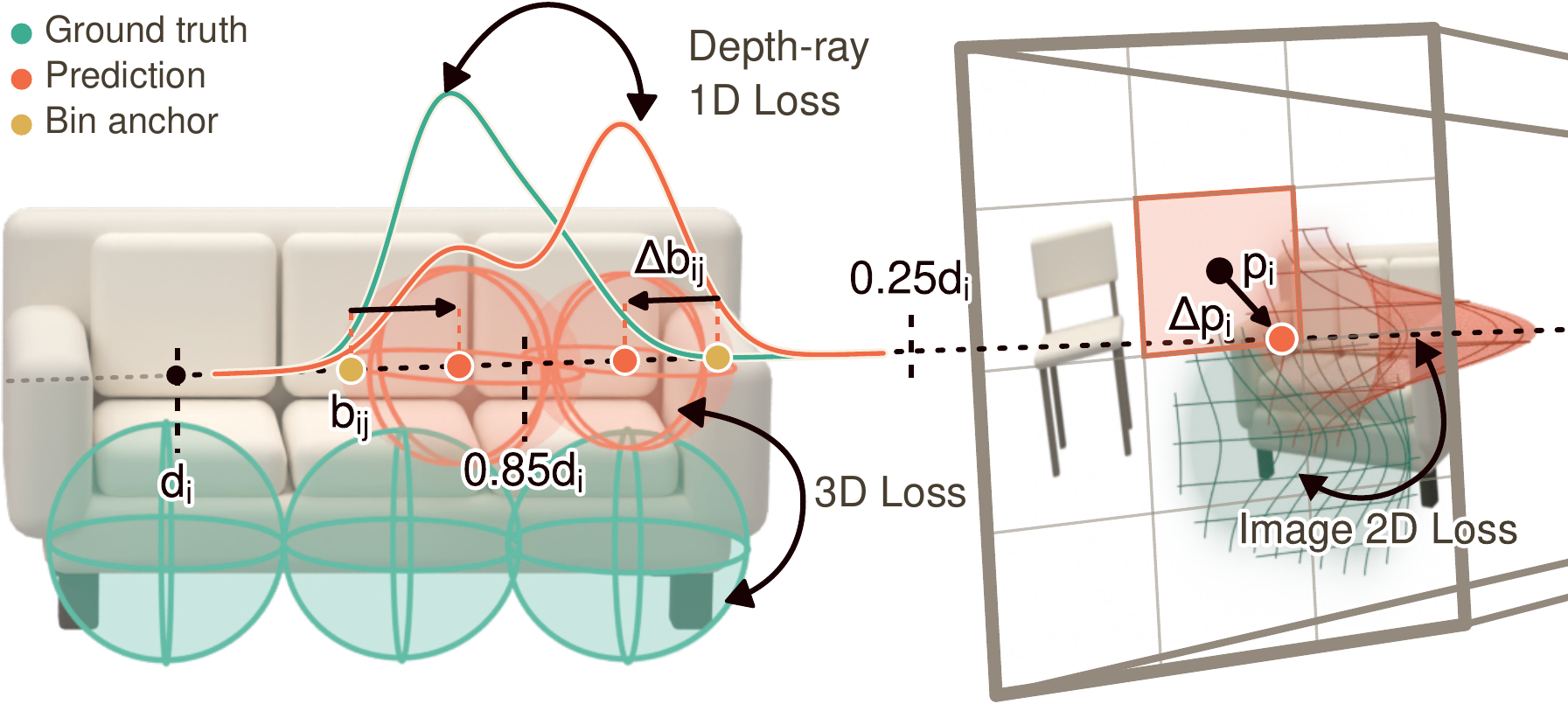}}

\caption{\textbf{Prediction \& loss.} Each patch casts a ray through its center shifted by $\Delta\mathbf{p}_i$, with depth bins around the GFM depth $d_i$ holding Gaussians shifted by $\Delta b_{ij}$. The 3D, image, and ray losses compare prediction and ground truth in 3D, in each view, and along patch rays. The image and ray losses project the prediction with the GFM camera it came from and the ground truth with the true one, so both are independent of estimated-camera errors, and the image loss lets 2D labels supervise the density.} 

  \label{fig:supervision}
\end{figure}

Rather than predicting Gaussian parameters autoregressively, a lightweight decoder decodes the final-layer state $G$ that emits a grounding token~\cite{lai2024lisa} (\cref{fig:architecture}). As a single latent was shown to bottleneck grounding~\cite{lin2026qwen3d}, the decoder reads the vision tokens $V'$ and query tokens $Q'$, projected to a width $C'$, and a learned embedding marks the first view, which holds the observer's view if any. $L$ two-way attention blocks~\cite{carion2020detr, kirillov2023sam} refine $G$ together with $K$ learned proposals $O_{1:K}$, making the proposals and vision tokens specific to the target. Each refined proposal $\mathbf{o}^{*}_{k}$ then proposes a distribution over the superpatches of all views, and a linear layer and a softmax over the proposals give their weights $w_k$,
\begin{equation}
  p(\text{superpatch}_{n,t}) = \sum_{k=1}^{K} w_k \operatorname*{softmax}_{(n,t)}\!\left(\frac{\mathbf{o}^{*}_{k} \cdot \mathbf{v}^{*}_{n,t}}{\sqrt{C'}}\right),
  \label{eq:token_mass}
\end{equation}
where $\mathbf{v}^{*}_{n,t}$ is the refined vision token covering $\text{superpatch}_{n,t}$. Mixing after the softmax lets proposals cover disjoint regions. A per-token MLP head decodes each superpatch into Gaussians from its refined token $\mathbf{v}^{*}_{n,t}$. Unlike pixelSplat~\cite{charatan2024pixelsplat}, which casts a ray per pixel, we cast a ray per patch $\mathbf{p}_i$ of the superpatch, through its center shifted by a predicted offset $\Delta\mathbf{p}_i$ of at most one patch width $P$, and place $B = 4$ bins with edges at $(0.25, 0.85, 1, 1.2, 2.5)\,d_i$, where $d_i$ is the GFM depth of the patch the ray lands in, modeling free space in front, occupied space in the center, and occluded space behind (\cref{fig:supervision}). Since we model volumes rather than surfaces, every ray keeps all 4 bin components allowing it to hold mass at several depths. The head predicts a logit, normalized by a softmax over the superpatch's patches into $p(\mathbf{p}_i \mid \text{superpatch}_{n,t})$, and for each bin $b_{ij}$, a logit, normalized by a softmax over the $B$ bins into $p(b_{ij} \mid \mathbf{p}_i)$, an offset $\Delta b_{ij}$ that places the Gaussian at depth $z_{ij}$ within the bin, per-axis scales $\mathbf{s}_{ij}$ in units of the patch footprint, and an orientation as a unit quaternion giving the rotation $\mathbf{R}_{ij}$ in the camera frame. Formally:
\begin{equation}
  \boldsymbol{\Sigma}_{ij} = \mathbf{R}_{ij} \operatorname{diag}\!\left(\boldsymbol{\sigma}_{ij}\right)^{2} \mathbf{R}_{ij}^{\top}, \quad
  \boldsymbol{\sigma}_{ij} = \mathbf{s}_{ij} \, \frac{P z_{ij}}{f_n},
  \label{eq:gaussian_params}
\end{equation}
where the footprint $P z_{ij} / f_n$ is the metric width of one patch at depth $z_{ij}$, with $f_n$ the GFM's estimated focal length of view $n$ and $P$ in pixels. The mean $\boldsymbol{\mu}_{ij}$ is the point at depth $z_{ij}$ on the shifted ray, and the GFM's estimated pose of view $n$ lifts $\boldsymbol{\mu}_{ij}$ and $\boldsymbol{\Sigma}_{ij}$ to the shared prediction frame. Each superpatch thus yields 16 Gaussians, and each component $c = (n,t,i,j)$ of \cref{eq:gmm} receives the weight
\begin{equation}
  \omega_c = p(\text{superpatch}_{n,t}) \, p(\mathbf{p}_i \mid \text{superpatch}_{n,t}) \, p(b_{ij} \mid \mathbf{p}_i).
  \label{eq:component_weight}
\end{equation}

\subsection{Training Objective}
\label{sec:loss}
We seek a differentiable objective that can (1) fit arbitrary shapes and multimodal distributions, (2) push the model to degrade gracefully when uncertain, and (3) provide dense supervision. Photometric objectives from 3DGS do not suit our setting, as our Gaussians describe a density, so closer components do not occlude farther ones, and components carry no appearance. We instead minimize the KL divergence between the ground-truth density $p$ and the predicted GMM $\hat{p}_\theta$, which instantiates $D$ in \cref{eq:objective}:
$D_{\mathrm{KL}}\big(p \,\|\, \hat{p}_\theta\big) = -\mathbb{E}_{\mathbf{x} \sim p}\big[\log \hat{p}_\theta(\mathbf{x})\big] - H(p).
  $
Since the entropy $H(p)$ does not depend on $\theta$, minimizing the KL divergence amounts to minimizing the negative log-likelihood (NLL) of ground-truth samples under the prediction. We thus minimize
\begin{equation}
  \mathcal{L}_{3D} = -\mathbb{E}_{\mathbf{x} \sim p}\big[\log \hat{p}_\theta(\mathbf{x})\big],
  \label{eq:loss_3d}
\end{equation} 
which we estimate with Monte Carlo sampling from the ground-truth (GT) distribution. As GT samples do not depend on $\theta$, gradients flow through $\log \hat{p}_\theta$ directly. %
To allow our model to be directly supervised in 2D, and to densify supervision, we augment $\mathcal{L}_{3D}$ with a 2D image loss and a 1D ray loss as shown in \cref{fig:supervision}. The image loss compares the two densities in each view $n$ in which the ground truth is visible, after projecting them onto the image: %
\begin{equation}
  \mathcal{L}_{2D} = -\,\mathbb{E}_{n}\, \mathbb{E}_{\mathbf{u} \sim \pi_n(p)}\big[\log (\pi_n(\hat{p}_\theta)[\mathbf{u}])\big],
  \label{eq:loss_2d}
\end{equation}
where we project the samples of $p$ directly, and compute $\pi_n(\hat{p}_\theta)$ as a 2D GMM with EWA splatting as in 3DGS. Similarly, the 1D ray loss compares the two densities along the ray of each patch $\mathbf{p}_i$, after restricting them with $\tau_i$ to the segment of the ray covered by the patch's bins and renormalizing:
\begin{equation}
  \mathcal{L}_{1D} = -\,\mathbb{E}_{n}\, \mathbb{E}_{i \sim w_n}\, \mathbb{E}_{z \sim \tau_i(p)}\big[\log (\tau_i(\hat{p}_\theta)[z])\big],
  \label{eq:loss_1d}
\end{equation}
where $i$ runs over the rays of view $n$, one per patch, and $w_n$ selects them in proportion to the ground-truth mass they carry (see supp.). Note how both $\mathcal{L}_{2D}$ and  $\mathcal{L}_{1D}$ work in the local frame of each camera, hence they are insensitive to errors in the estimated poses and intrinsics, which only $\mathcal{L}_{3D}$ penalizes. 
Our training objective is then:
\begin{equation}
  \mathcal{L} = \mathcal{L}_{\text{text}} + \beta_{3D}\,\mathcal{L}_{3D} + \beta_{2D}\,\mathcal{L}_{2D} + \beta_{1D}\,\mathcal{L}_{1D},
  \label{eq:total_loss}
\end{equation}
where $\mathcal{L}_{\text{text}}$ is the language modeling loss and the $\beta$'s are hyperparameters.

\begin{figure}[t]
  \centering
  \includegraphics[width=\linewidth]{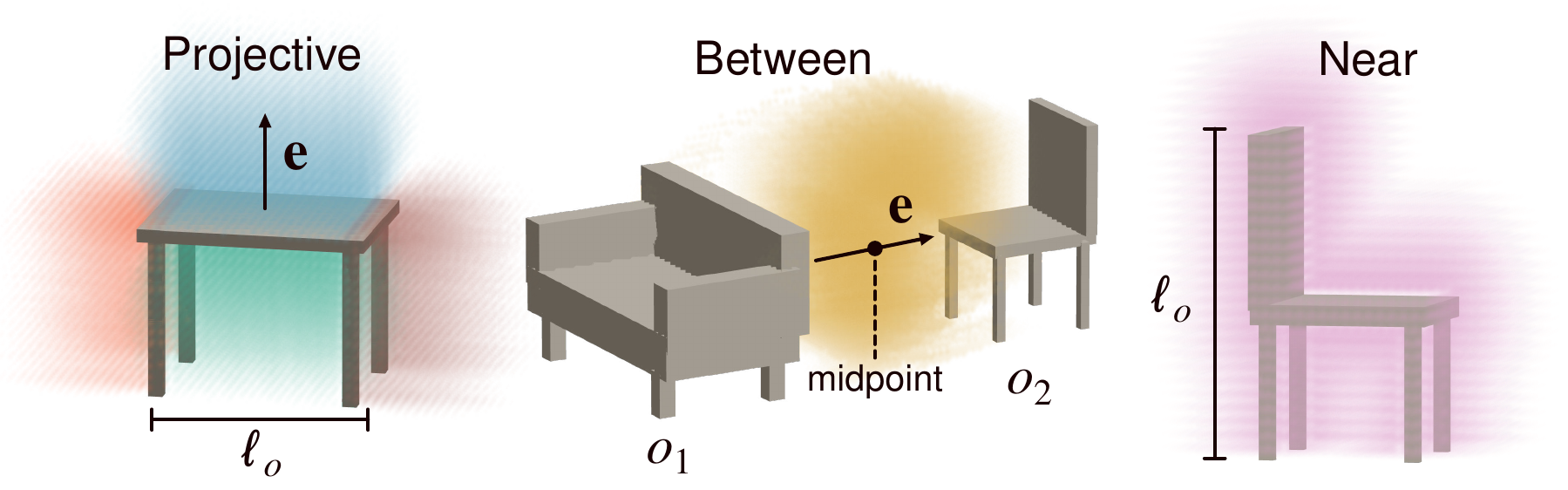}
  \caption{\textbf{Relation regions.} Projective relations score voxels by their angle from the direction $\mathbf{e}$ and their distance relative to the anchor's extent $\ell_o$, \emph{between} intersects the regions of $o_1$ and $o_2$ and favors their midpoint, and \emph{near} decays with distance relative to $\ell_o$.}
  \label{fig:volume_generation}
\end{figure}
\section{Data Generation: Question-GMM Pairs for Object and Free-Space Grounding}
\label{sec:datapipeline}

This section describes how we generate pairs of question and annotated GMMs for object and free-space grounding, to obtain our datasets: \dataset and \testset.
 Then~\cref{sec:experimental_setup} discusses how we  
combine our datasets with existing datasets for 2D pointing and QA.
We add question-GMM pair annotations on top of 
 ScanNet~\cite{dai2017scannet} and GraspNet~\cite{fang2020graspnet}, leveraging the corresponding images and 3D segmented point clouds.
 For object-referring questions, we build a GMM covering the object volume (\cref{sec:scene_processing}), while we adopt a cognitive-science-inspired approach to annotate  question-GMM pairs for free space and surfaces (\cref{sec:freeSpaceAnnotations}). 
 In both cases, we first obtain a voxel-based representation of the target density, which we then fit with a GMM.
 Statistics for the resulting datasets are given in~\cref{sec:dataset_testet}.

\subsection{Scene Pre-Processing and Object Grounding}
\label{sec:scene_processing}
We use the semantic point clouds and camera information to build an object-observation mapping $\Phi$, which assigns each object the views that observe it best. Then, for each object, we use an LLM $\mathcal{A}$ to infer each object's attributes from these views, which we sample for question generation (e.g., ``the brown leather couch'').
To obtain the corresponding GMM, 
we use the object views and 3D points to predict scene-aligned object meshes with ShapeR~\cite{siddiqui2026shaper}, and alpha-wrap them~\cite{alliez2024cgalalphawrap} into watertight meshes. We then use the meshes to obtain a voxelized occupancy map $\Omega$ of the scene~\cite{elfes1989occupancy,alama2025rayfronts}. 
 For each object, we fit a GMM of up to 100 components to the corresponding voxels (see supp.).

\subsection{Modeling 3D Free-Space Grounding}
\label{sec:freeSpaceAnnotations}
Our design of the target distributions for free-space grounding draws on cognitive science findings on how people interpret spatial language regions \cite{gapp1994basic,gapp1995angle,franklin1995parsing,levinson1996frames}. Note that while existing 3D datasets annotate free space only as places to put a specified object, either as candidate placements~\cite{abdelreheem2025placeit3d} or as a single box of given dimensions~\cite{wang2025anywhere3d}, our queries ask for the whole region a phrase refers to
(``the free volume in front of the chair'', ``the top surface of the dining table'').

We model six projective relations (\emph{in front of}, \emph{behind}, \emph{left of}, \emph{right of}, \emph{above}, \emph{below}), in an observer-relative or object-intrinsic frame~\cite{levinson1996frames}, as well as \emph{near} and \emph{between} relations. All relations are with respect to one or more \emph{anchor} objects.

\myParagraph{Projective relations} 
As in Gapp's model~\cite{gapp1994basic}, we score each voxel of the occupancy map $\Omega$ by the product of a directional term (function of a direction $\mathbf{e}$) and a proximity term (function of the distance from the anchor object). For object-intrinsic relations, the direction $\mathbf{e}$ follows the anchor's orientation (e.g., frontal direction for \emph{in front of} relations); for observer-relative relations, $\mathbf{e}$ is determined by the frame of the reference view $I_r$~\cite{levinson1996frames} 
(see~\cref{fig:volume_generation}).
From the points on the surface of anchor $o$ that face $\mathbf{e}$, we cast rays within a $140^\circ$ cone. Each voxel $\mathbf{x}$ takes the smallest angle $\gamma$ and the shortest distance $\delta$ among the rays reaching it, with distances divided by the anchor's largest extent $\ell_o$ since proximity is relative to the anchor's size. Voxels reached by many rays are more reliable, so we also give a small weight to $\nu$, the fraction of rays reaching $\mathbf{x}$. Formally:
\begin{equation}
\rho_{o,\mathbf{e}}(\mathbf{x}) = \exp\Big(-\kappa_\gamma \frac{2\gamma}{\pi} - \kappa_\delta \frac{\delta}{\ell_o} - \kappa_\nu (1-\nu)\Big),
\label{eq:dir_score}
\end{equation}
with $(\kappa_\gamma, \kappa_\delta, \kappa_\nu) = (1, 0.25, 0.05)$ by default. Its 0.5 level spans about $125^\circ$ at the anchor, matching the \emph{front} region of~\cite{franklin1995parsing}, and reaches $2.8\,\ell_o$ along $\mathbf{e}$ (qualitatively chosen).

\myParagraph{Between} A location lies between anchors $o_1$ and $o_2$ if it is in front of each as seen from the other~\cite{gapp1994basic}, that is, in the intersection of two projective regions~\cite{bloch2006between}. However, distance scoring changes to favor the midpoint instead of proximity to the anchors. Thus, we reuse \cref{eq:dir_score} with $\mathbf{e}$ being the unit direction from $o_1$ to $o_2$ and redefine the distance term to be a function of the normalized offset $\xi(\mathbf{x}) \in [0,1]$ between a point $\mathbf{x}$ and the midpoint between the anchor objects (with $\kappa_\xi=0.7$): %
\begin{equation}
\rho_{\text{btw}}(\mathbf{x}) = \rho_{o_1,\mathbf{e}}(\mathbf{x})\, \rho_{o_2,-\mathbf{e}}(\mathbf{x})\, \exp\big(-\kappa_\xi\, \xi(\mathbf{x})^2\big).
\label{eq:between}
\end{equation}

\myParagraph{Near} The closeness between a location and an anchor object is judged relative to the anchor's size~\cite{gapp1994basic,carlson2005near} and fades gradually with the distance to the anchor's surface~\cite{kelleher2009applying}. Thus, we only use the distance term of \cref{eq:dir_score} with $\kappa_\delta = 0.7$ so that the score reaches 0.5 about one anchor size away.
For every relation, we treat the final score as an unnormalized density. The voxels that score at least 0.5 define the target $p$, which we compress into a GMM by weighted EM, choosing the number of components by BIC~\cite{dempster1977em,schwarz1978dimension}.
The interested reader can find more details about {\bf modifiers} (e.g., ``\emph{immediately} near'') and {\bf subspace filters} (e.g., surface vs. volume) in the supplementary.

\label{sec:data_freespace}

\subsection{\dataset and \testset}
\label{sec:dataset_testet}
\myParagraph{Question-GMM pairs}  In each ScanNet~\cite{dai2017scannet} and GraspNet~\cite{fang2020graspnet} scene, we select each annotated object as an anchor (or consider pairs of objects for \emph{between} relations), and formulate object-grounding or free-space grounding questions.
The anchor is referred to either by its class and attributes, or by a human referring expression from ScanRefer~\cite{chen2020scanrefer} or ReferIt3D~\cite{achlioptas2020referit3d}. 
Then, the corresponding GMM is obtained as in~\cref{sec:scene_processing} for object grounding or~\cref{sec:freeSpaceAnnotations} for free-space grounding.
 If an annotated free-space region produces no valid voxels, the answer turns into a textual negative (``No such space exists''). Examples are in the supplementary.

\myParagraph{\dataset} Running our pipeline on 1,182 indoor and 130 tabletop training scenes, none shared with the test set, yields 3.2M questions. Most anchors are named by referring expressions from Sr3D (41\%), Nr3D (19\%), and ScanRefer (16\%), the rest by their class and attributes. Questions are 80\% observer-relative, 14\% object-intrinsic, and 6\% \emph{near} or \emph{between}.
We do not guarantee uniqueness for class-based referring (e.g., the question might mention a chair, but there are multiple chairs in the scene). 

\myParagraph{\testset{}}
To create a reliable test set, we use our pipeline to generate $\sim$2K questions with unique targets, balanced across the relations we support, on 141 of the 312 official ScanNet validation scenes. We manually grade each question as a whole (clarity of the question, completeness and accuracy of the region, and ambiguity) on a 0--3 scale (0: wrong, 1: noisy, 2: okay, 3: good). Overall, 90\% scored noisy or better and 61\% okay or better. Object-frame questions scored 12\% lower than observer-frame ones due to errors in intrinsic orientation, and \emph{behind} scored 16\% below the mean due to occupancy maps left incomplete by occlusion and the many objects backed by a wall. We keep the 1K highest-rated questions whose grades were all okay or better as \testset, spanning 135 scenes.

\section{Training and Implementation Details}
\label{sec:experimental_setup}

\myParagraph{Training datasets}
We augment \dataset with 
the multi-view 3D object referring datasets ScanRefer~\cite{chen2020scanrefer}, ReferIt3D~\cite{achlioptas2020referit3d}, and Multi3DRefer~\cite{zhang2023multi3drefer} (flattened), whose targets we convert into densities over the volumes of the objects (using the same approach in \cref{sec:scene_processing}). 
To learn 2D free-space pointing, 
we include RoboSpatial~\cite{song2025robospatial}, RefSpatial~\cite{zhou2025roborefer}, and RoboPoint~\cite{yuan2024robopoint}. We generate RoboSpatial data and use its targets as 3D GMMs. We lift RefSpatial points into 3D Gaussians using metric depth when available, and otherwise keep them in 2D along with RoboPoint, training them only with the image loss. Finally, to improve generalization, we include the RefCOCO family~\cite{kazemzadeh2014referitgame,yu2016refcoco, mao2016refcocog, liu2023gres, lin2014coco} with masks lifted to 3D using MoGe-3~\cite{kong2026moge3}, and QA datasets (ScanQA~\cite{azuma2022scanqa} and SQA3D~\cite{ma2023sqa3d}).

\myParagraph{Implementation details}
We use Qwen3-VL-2B and 4B backbones~\cite{bai2025qwen3vl} and use Pi3X~\cite{wang2026pi3} as the frozen GFM. We fine-tune the language model with LoRA~\cite{hu2022lora} (rank 32, alpha 64) and train the fusion modules and the decoder in full. 
Each optimizer step contains $\sim2K$ views packing 1, 4, 16, and 32 view questions. We set all loss $\beta$'s to 1 and train with AdamW with a learning rate of $10^{-4}$ and a WSD-S schedule~\cite{wen2025wsd} decaying to $10^{-5}$ every 5K steps for validation. We train for 25K steps for $\sim1800$ H200 GPU hours.

\newif\ifshowjsd
\showjsdfalse
\ifshowjsd
  \newcommand{\jsd}[1]{#1 &}
  \newcommand{\acchead}[1]{#1}
  \newcommand{\fsall}{25}\newcommand{\fsgroup}{3}\newcommand{\fsframe}{9}\newcommand{\fspair}{6}
  \newcommand{\fsrulestop}{\cmidrule(lr){2-10} \cmidrule(lr){11-16} \cmidrule(lr){17-22}}
  \newcommand{\fsrulesgroup}{\cmidrule(lr){2-4} \cmidrule(lr){5-7} \cmidrule(lr){8-10} \cmidrule(lr){11-13} \cmidrule(lr){14-16} \cmidrule(lr){17-19} \cmidrule(lr){20-22} \cmidrule(lr){23-25}}
  \newcommand{\fscols}{l *{8}{ccc}}
  \newcommand{\fssep}{1.7pt}
\else
  \newcommand{\jsd}[1]{}
  \newcommand{\acchead}[1]{@#1}
  \newcommand{\fsall}{17}\newcommand{\fsgroup}{2}\newcommand{\fsframe}{6}\newcommand{\fspair}{4}
  \newcommand{\fsrulestop}{\cmidrule(lr){2-7} \cmidrule(lr){8-11} \cmidrule(lr){12-15}}
  \newcommand{\fsrulesgroup}{\cmidrule(lr){2-3} \cmidrule(lr){4-5} \cmidrule(lr){6-7} \cmidrule(lr){8-9} \cmidrule(lr){10-11} \cmidrule(lr){12-13} \cmidrule(lr){14-15} \cmidrule(lr){16-17}}
  \newcommand{\fscols}{l *{8}{cc}}
  \newcommand{\fssep}{3pt}
\fi
\begin{table*}[t]
  \centering
  \footnotesize
  \setlength{\tabcolsep}{\fssep}
  \resizebox{0.9\textwidth}{!}{%
  \expandafter\tabular\expandafter{\fscols}
    \toprule
    & \multicolumn{\fsframe}{c}{Frame of reference} & \multicolumn{\fspair}{c}{Subspace} & \multicolumn{\fspair}{c}{Anchor} & \multicolumn{\fsgroup}{c}{} \\
    \fsrulestop
    & \multicolumn{\fsgroup}{c}{Object} & \multicolumn{\fsgroup}{c}{Observer} & \multicolumn{\fsgroup}{c}{Agnostic} & \multicolumn{\fsgroup}{c}{Volume} & \multicolumn{\fsgroup}{c}{Surface} & \multicolumn{\fsgroup}{c}{Unique} & \multicolumn{\fsgroup}{c}{Multiple} & \multicolumn{\fsgroup}{c}{All} \\
    \fsrulesgroup
    Method & \jsd{JSD} \acchead{0.6} & \acchead{0.33} & \jsd{JSD} \acchead{0.6} & \acchead{0.33} & \jsd{JSD} \acchead{0.6} & \acchead{0.33} & \jsd{JSD} \acchead{0.6} & \acchead{0.33} & \jsd{JSD} \acchead{0.6} & \acchead{0.33} & \jsd{JSD} \acchead{0.6} & \acchead{0.33} & \jsd{JSD} \acchead{0.6} & \acchead{0.33} & \jsd{JSD} \acchead{0.6} & \acchead{0.33} \\
    \midrule
    \multicolumn{\fsall}{l}{\textit{Frontier generalist agents}} \\
    Claude Opus 5.5~\cite{anthropic2026opus55} & \jsd{.79} 24.6 & 8.2 & \jsd{.74} 29.4 & 7.8 & \jsd{.71} 33.3 & 8.9 & \jsd{.67} 41.1 & 13.8 & \jsd{.84} 13.8 & 1.5 & \jsd{.72} 32.1 & 8.5 & \jsd{.77} 26.4 & 7.9 & \jsd{.75} 28.5 & 8.1 \\
    \quad + tools + \engkit{}$^*$ & \jsd{.74} 30.4 & 10.0 & \jsd{.67} 41.4 & 15.1 & \jsd{.63} 51.2 & 15.5 & \jsd{.60} 54.2 & 20.7 & \jsd{.79} 22.2 & \second{5.2} & \jsd{.65} 44.8 & 15.1 & \jsd{.71} 36.3 & 12.6 & \jsd{.69} 39.4 & 13.5 \\
    GPT-6 Astra~\cite{openai2026gpt6astra} & \jsd{.76} 25.2 & 8.2 & \jsd{.75} 29.2 & 6.0 & \jsd{.72} 27.4 & 7.1 & \jsd{.66} 42.6 & 12.7 & \jsd{.85} 10.2 & 0.2 & \jsd{.72} 32.1 & 7.7 & \jsd{.77} 25.0 & 6.5 & \jsd{.75} 27.6 & 6.9 \\
    \quad + tools + \engkit{}$^*$ & \jsd{\third{.69}} \third{40.1} & 12.5 & \jsd{.66} 42.4 & 12.5 & \jsd{.57} 54.8 & 25.6 & \jsd{.55} \third{62.2} & 24.8 & \jsd{.78} 22.2 & 3.0 & \jsd{.61} 50.3 & 19.2 & \jsd{.68} \third{39.9} & 12.1 & \jsd{.66} 43.7 & 14.7 \\
    \midrule
    \multicolumn{\fsall}{l}{\textit{3D box prediction}} \\
    Qwen3-VL-4B~\cite{bai2025qwen3vl}, 1v & \jsd{.98} 0.3 & 0.0 & \jsd{.95} 1.6 & 0.2 & \jsd{.97} 0.0 & 0.0 & \jsd{.94} 1.3 & 0.2 & \jsd{.98} 0.4 & 0.0 & \jsd{.96} 0.3 & 0.0 & \jsd{.96} 1.3 & 0.2 & \jsd{.96} 0.9 & 0.1 \\
    Qwen3-VL-4B~\cite{bai2025qwen3vl}, 32v & \jsd{.98} 0.0 & 0.0 & \jsd{.97} 1.6 & 0.4 & \jsd{.99} 0.0 & 0.0 & \jsd{.97} 1.5 & 0.4 & \jsd{.99} 0.0 & 0.0 & \jsd{.98} 0.8 & 0.6 & \jsd{.98} 0.8 & 0.0 & \jsd{.98} 0.8 & 0.2 \\
    GAP-MLLM~\cite{zhang2026gapmllm} & \jsd{.95} 0.6 & 0.0 & \jsd{.94} 1.0 & 0.2 & \jsd{.93} 2.4 & 0.0 & \jsd{.92} 2.0 & 0.2 & \jsd{.97} 0.0 & 0.0 & \jsd{.93} 1.6 & 0.0 & \jsd{.95} 0.8 & 0.2 & \jsd{.94} 1.1 & 0.1 \\
    GAP-MLLM-\dataset & \jsd{.81} 21.0 & 7.0 & \jsd{.61} \third{49.3} & 26.4 & \jsd{.59} 51.2 & \third{30.4} & \jsd{.54} 58.8 & 35.0 & \jsd{.82} 18.8 & \third{4.1} & \jsd{.61} 48.6 & 25.5 & \jsd{.71} 35.5 & 17.9 & \jsd{.67} 40.3 & 20.7 \\
    \midrule
    \engpipe{}$^*$ & \jsd{.75} 28.0 & \third{12.8} & \jsd{\third{.56}} \second{51.5} & \third{27.2} & \jsd{\third{.50}} \third{61.3} & \first{35.7} & \jsd{\third{.53}} 58.1 & \third{37.8} & \jsd{\third{.70}} \third{30.7} & \first{7.8} & \jsd{\third{.54}} \third{58.8} & \first{33.8} & \jsd{\third{.65}} 37.7 & \third{18.2} & \jsd{\third{.61}} \third{45.4} & \third{23.9} \\
    \method-3B & \jsd{\second{.60}} \second{48.0} & \second{14.0} & \jsd{\second{.49}} \first{71.6} & \second{28.8} & \jsd{\second{.46}} \second{75.0} & \second{33.3} & \jsd{\second{.42}} \first{79.5} & \second{44.3} & \jsd{\second{.64}} \second{46.9} & 1.9 & \jsd{\second{.47}} \second{73.9} & \third{30.2} & \jsd{\second{.55}} \second{59.0} & \second{21.5} & \jsd{\second{.52}} \second{64.4} & \second{24.7} \\
    \method-5B & \jsd{\first{.58}} \first{51.7} & \first{17.9} & \jsd{\first{.48}} \first{71.6} & \first{29.8} & \jsd{\first{.45}} \first{76.8} & \second{33.3} & \jsd{\first{.41}} \second{78.2} & \first{47.7} & \jsd{\first{.63}} \first{51.6} & 1.9 & \jsd{\first{.46}} \first{74.5} & \second{33.0} & \jsd{\first{.54}} \first{61.0} & \first{22.8} & \jsd{\first{.51}} \first{65.9} & \first{26.5} \\
    \bottomrule
  \endtabular}

\caption{3D free-space grounding on \testset, accuracy (\%) at JSD $\leq 0.6$ and $\leq 0.33$, with the \colorbox{rankFirst}{first}, \colorbox{rankSecond}{second}, and \colorbox{rankThird}{third} best per column. Agnostic frames cover \emph{between} and \emph{near}. With + tools, agents also run code and call \engkit, our toolbox that generated the targets (\cref{sec:datapipeline}). $^*$With Pi3X-estimated depth and poses only.}

  \label{tab:free_space_3d}
\end{table*}

\section{Experiments and Discussion}
\label{sec:results}

We show that \method provides a unified solution for 3D free space grounding (\cref{sec:results_3d_freespace}), 3D object grounding (\cref{sec:results_objref}), and 2D pointing (\cref{sec:results_2d_freespace}). We conduct ablations over our training loss components, GFM fusion, and data mixes, which we postpone to the supplementary material due to space constraints.

\subsection{3D Free-Space Grounding}
\label{sec:results_3d_freespace}

\myParagraph{Evaluation setup and baselines} We evaluate on \testset, where each question comes with a fixed set of 32 uniformly sampled views including at least one view of the anchor (first for observer-relative, at a random position otherwise). As no available method predicts 3D volumes or densities for a spatial query (\cref{sec:rw_freespace}), we prompt frontier MLLMs, GPT-6 Astra and Claude Opus 5.5, to output one or more gravity-aligned 3D boxes in the frame of a view of their choice, giving them ground-truth intrinsics, camera height, and tilt, and a description of how the test set was built to avoid convention mismatches. With \emph{+ tools}, they can also run code and call \engkit on Pi3X's estimated geometry. We further test the zero-shot transfer of our base model, Qwen3-VL-4B, and of GAP-MLLM, the strongest multi-view model whose architecture can regress free space, which we also retrain on our data mixed with its own. Each predicted box is converted to a Gaussian with matching moments. Lastly, we test our engineered baseline, \engpipe, in which Qwen3-VL-4B parses the query and locates the anchor, SAM2~\cite{ravi2025sam2} segments it, Pi3X~\cite{wang2026pi3} lifts it to 3D, and OAV2~\cite{wang2025orientanythingv2} estimates its front, before \engkit applies the same rules that generated the ground truth. 
Since targets are densities rather than voxels or boxes, we adopt a metric based on the Jensen-Shannon divergence (JSD) between the target $p$ and a predicted density $\hat{p}$,
\begin{equation}
  \mathrm{JSD}(p, \hat{p}) = \tfrac{1}{2} D_{\mathrm{KL}}\big(p \,\|\, m\big) + \tfrac{1}{2} D_{\mathrm{KL}}\big(\hat{p} \,\|\, m\big),
  \label{eq:jsd}
\end{equation}
where $m = \tfrac{1}{2}(p + \hat{p})$ and logarithms are base 2. JSD is symmetric, bounded in $[0, 1]$, and interpretable. Analogous to IoU, we report accuracy at JSD $\leq 0.6$ and $\leq 0.33$, which for two uniform densities over equal volumes correspond to IoU 0.25 and about 0.5.

\begin{figure}[t]
  \centering
  \includegraphics[width=\linewidth]{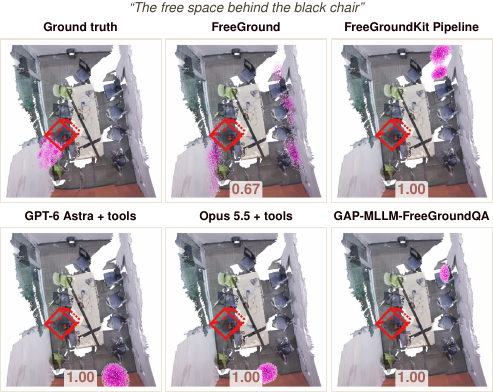}
  \caption{An ambiguous query is shown with the anchor in red, density in magenta, and JSD displayed (lower is better). All baselines are confidently wrong while \method highlights all plausible regions.}
  \label{fig:qualitative}
\end{figure}

\myParagraph{Results}  \method comfortably surpasses frontier generalists despite their access to privileged information (\cref{tab:free_space_3d}). Tool use lifts both agents by 11 to 16 points at JSD 0.6, yet the best, GPT-6 Astra with tools, still trails \method-5B by 22 points (43.7 vs.\ 65.9). Existing 3D grounding models fail zero-shot ($\leq$1.1), and retraining GAP-MLLM on our data only lifts it to 40.3. \engpipe is the strongest baseline at 0.6 (45.4) trailing \method by 20.5, with notably strong JSD 0.33 performance in surface, frame agnostic, and unique-anchor questions. Once \engpipe identifies the anchor, it applies the same rules that generated the labels and outlines the region to high accuracy, while \method finds the right region much more often, beating it consistently at JSD 0.6. Object-frame questions remain the hardest for all methods, and surfaces are near zero at 0.33 since centimeter offsets of a thin target drop JSD rapidly. \Cref{fig:qualitative} highlights our model's uncertainty awareness when faced with an ambiguous query, capturing all plausible regions while all baselines fail confidently.

\

\subsection{3D Object Referring Expressions}
\label{sec:results_objref}

\providecommand{\grouprulefill}{{\color{gray!50}\leaders\hrule height 0.6ex depth -0.55ex\hskip 0pt plus 1filll}}
\providecommand{\grouptitle}[2]{\multicolumn{#1}{l@{\hskip 0.4em\grouprulefill\hskip\tabcolsep}}{#2}}
\begin{table}[t]
  \centering
  \footnotesize
  \setlength{\tabcolsep}{1.65pt}
  \scalebox{0.95}{%
  \begin{tabular}{l c cc cc cc cc}
    \toprule
    & & \multicolumn{4}{c}{ScanRefer} & \multicolumn{4}{c}{Nr3D} \\
    \cmidrule(lr){3-6} \cmidrule(lr){7-10}
    & & \multicolumn{2}{c}{Direct} & \multicolumn{2}{c}{Refined} & \multicolumn{2}{c}{Direct} & \multicolumn{2}{c}{Refined} \\
    \cmidrule(lr){3-4} \cmidrule(lr){5-6} \cmidrule(lr){7-8} \cmidrule(lr){9-10}
    Method & Size & .25 & .5 & .25 & .5 & .25 & .5 & .25 & .5 \\
    \midrule
    \multicolumn{10}{l}{\textbf{3D inputs:} \textit{depth, intrinsics, poses, optionally mesh or top-down map}} \\
    \grouptitle{10}{\textit{Grounding via selecting from input object proposals}} \\
    \textcolor{fgTaupe}{GPT4Scene~\cite{qi2026gpt4scene}} & \textcolor{fgTaupe}{7B} & \textcolor{fgTaupe}{--} & \textcolor{fgTaupe}{--} & \textcolor{fgTaupe}{62.6} & \textcolor{fgTaupe}{57.0} & \textcolor{fgTaupe}{--} & \textcolor{fgTaupe}{--} & \textcolor{fgTaupe}{--} & \textcolor{fgTaupe}{--} \\
    \textcolor{fgTaupe}{S$^2$-MLLM~\cite{xu2026s2mllm}} & \textcolor{fgTaupe}{7B} & \textcolor{fgTaupe}{--} & \textcolor{fgTaupe}{--} & \textcolor{fgTaupe}{59.2} & \textcolor{fgTaupe}{52.7} & \textcolor{fgTaupe}{--} & \textcolor{fgTaupe}{--} & \textcolor{fgTaupe}{50.6} & \textcolor{fgTaupe}{--} \\
    \textcolor{fgTaupe}{VEGA-3D~\cite{wu2026vega3d}} & \textcolor{fgTaupe}{8.3B} & \textcolor{fgTaupe}{--} & \textcolor{fgTaupe}{--} & \textcolor{fgTaupe}{63.2} & \textcolor{fgTaupe}{56.2} & \textcolor{fgTaupe}{--} & \textcolor{fgTaupe}{--} & \textcolor{fgTaupe}{--} & \textcolor{fgTaupe}{--} \\
    \textcolor{fgTaupe}{EG-3DVG~\cite{park2026eg3dvg}} & \textcolor{fgTaupe}{--} & \textcolor{fgTaupe}{--} & \textcolor{fgTaupe}{--} & \textcolor{fgTaupe}{58.5} & \textcolor{fgTaupe}{52.4} & \textcolor{fgTaupe}{--} & \textcolor{fgTaupe}{--} & \textcolor{fgTaupe}{58.6} & \textcolor{fgTaupe}{--} \\
    \textcolor{fgTaupe}{SmartMage~\cite{zhang2026smartmage}} & \textcolor{fgTaupe}{8B} & \textcolor{fgTaupe}{--} & \textcolor{fgTaupe}{--} & \textcolor{fgTaupe}{65.9} & \textcolor{fgTaupe}{59.5} & \textcolor{fgTaupe}{--} & \textcolor{fgTaupe}{--} & \textcolor{fgTaupe}{--} & \textcolor{fgTaupe}{--} \\
    \textcolor{fgTaupe}{SmartMage-RGB~\cite{zhang2026smartmage}} & \textcolor{fgTaupe}{8B} & \textcolor{fgTaupe}{--} & \textcolor{fgTaupe}{--} & \textcolor{fgTaupe}{--} & \textcolor{fgTaupe}{54.1} & \textcolor{fgTaupe}{--} & \textcolor{fgTaupe}{--} & \textcolor{fgTaupe}{--} & \textcolor{fgTaupe}{--} \\
    \grouptitle{10}{\textit{Grounding over ground truth positioned 3D tokens}} \\
    \textcolor{fgTaupe}{LLaVA-3D~\cite{zhu2025llava3d}} & \textcolor{fgTaupe}{7B} & \textcolor{fgTaupe}{50.1} & \textcolor{fgTaupe}{42.7} & \textcolor{fgTaupe}{63.9} & \textcolor{fgTaupe}{58.6} & \textcolor{fgTaupe}{--} & \textcolor{fgTaupe}{--} & \textcolor{fgTaupe}{--} & \textcolor{fgTaupe}{--} \\
    \textcolor{fgTaupe}{UniVLG$^*$~\cite{jain2025univlg}} & \textcolor{fgTaupe}{0.6B} & \textcolor{fgTaupe}{--} & \textcolor{fgTaupe}{--} & \textcolor{fgTaupe}{63.5} & \textcolor{fgTaupe}{56.4} & \textcolor{fgTaupe}{--} & \textcolor{fgTaupe}{--} & \textcolor{fgTaupe}{58.3} & \textcolor{fgTaupe}{49.8} \\
    \textcolor{fgTaupe}{Qwen3D$^*$~\cite{lin2026qwen3d}} & \textcolor{fgTaupe}{7B} & \textcolor{fgTaupe}{--} & \textcolor{fgTaupe}{--} & \textcolor{fgTaupe}{62.8} & \textcolor{fgTaupe}{54.7} & \textcolor{fgTaupe}{--} & \textcolor{fgTaupe}{--} & \textcolor{fgTaupe}{58.0} & \textcolor{fgTaupe}{49.1} \\
    \midrule
    \multicolumn{10}{l}{\textbf{Multi-view RGB only (Coordinate Regression)}} \\
    SPAR~\cite{zhang2025spar} & 8B & 31.9 & 12.4 & 48.8 & 43.1 & -- & -- & -- & -- \\
    VG-LLM~\cite{zheng2025vgllm} & 4B & 36.4 & 11.8 & 53.5 & 47.5 & -- & -- & -- & -- \\
    VG-LLM~\cite{zheng2025vgllm} & 8B & 41.6 & 14.9 & 57.6 & 50.9 & -- & -- & -- & -- \\
    Reg3D~\cite{zheng2026reg3d} & 8B & -- & -- & 53.8 & 47.3 & -- & -- & -- & -- \\
    3D-RFT~\cite{linghu20263drft} & 4B & 42.9 & 15.9 & 54.6 & 48.1 & -- & -- & -- & -- \\
    GAP-MLLM$^\dagger$~\cite{zhang2026gapmllm} & 3B & \third{53.1} & \third{26.0} & \third{61.3} & \third{54.7} & 41.0 & \third{19.8} & \third{49.3} & \third{42.3} \\
    VLM-IE3D~\cite{li2026vlmie3d} & 3B & 43.2 & 16.9 & 55.4 & 48.9 & -- & -- & -- & -- \\
    CoordRefer~\cite{li2026coordrefer} & 2B & 51.1 & 23.6 & 60.0 & 53.4 & \third{42.1} & 17.2 & -- & -- \\
    \method & 3B & \second{61.7} & \second{38.2} & \second{63.2} & \second{56.3} & \second{53.1} & \second{30.8} & \second{55.9} & \second{48.3} \\
    \method & 5B & \first{63.5} & \first{40.4} & \first{65.0} & \first{57.8} & \first{56.0} & \first{33.4} & \first{58.2} & \first{50.6} \\
    \bottomrule
  \end{tabular}}

\caption{Object grounding accuracy (\%) at IoU 0.25 and 0.5. Refined boxes are snapped to or selected among Mask3D proposals, or ($^*$) bound segments of the ground-truth mesh. SmartMage-RGB is its RGB-only ablation. $^\dagger$Refined and Nr3D evaluated by us.}

  \label{tab:object_grounding}
\end{table}

\myParagraph{Evaluation setup and baselines} 
Following standard practice, we evaluate on ScanRefer and Nr3D using 32 uniformly sampled views only and report accuracy at IoU cutoffs 0.25 and 0.5 with and without Mask3D~\cite{schult2023mask3d} refinement. We compare against state-of-the-art models in RGB-only 3D object referring that regress 3D targets, but include comparisons against baselines that do referring via proposal classification and baselines that ground against ground-truth-positioned 3D tokens for completeness. We follow prior RGB-only work and restrict ourselves to a single GT pose to align our prediction frame with GT. Our model predicts a density, and to convert it to a 3D box, we select the 60\% highest density region (HDR) \cite{hyndman1996highestdensity}, cluster with DBSCAN \cite{ester1996dbscan}, and choose the box bounding the cluster containing the most mass. 

\myParagraph{Results} \method surpasses all RGB-only methods by at least 10 points on both benchmarks (\cref{tab:object_grounding}), reaching 63.5/40.4 on ScanRefer and 56.0/33.4 on Nr3D. Surprisingly, against proposal selection methods, which solve a simpler problem and use GT geometry, mesh, and top-down maps, our refined predictions come within 0.9/1.7 points of SmartMage. \emph{With a single density head that also grounds free space, \method sets a new state of the art against comparable methods and rivals methods that take privileged 3D scan information as input.}

\subsection{2D Free-Space Grounding}
\label{sec:results_2d_freespace}
\begin{table}[t]
  \centering
  \footnotesize
  \setlength{\tabcolsep}{2.25pt}
  \resizebox{1\columnwidth}{!}{%
  \begin{tabular}{l c cccc}
    \toprule
    Method & Train & W2P & RoboSp. & RefSp. & Avg. \\
    \midrule
    Qwen3-VL-2B~\cite{bai2025qwen3vl} & -- & 55.0\,{\scriptsize(0.9$\times$)} & 37.7\,{\scriptsize(8.5$\times$)} & 33.5\,{\scriptsize(0.8$\times$)} & 42.1 \\
    Qwen3-VL-4B~\cite{bai2025qwen3vl} & -- & 66.9\,{\scriptsize(0.9$\times$)} & 65.6\,{\scriptsize(8.5$\times$)} & 51.0\,{\scriptsize(0.8$\times$)} & 61.2 \\
    RoboRefer-RFT$^{*}$~\cite{zhou2025roborefer} & $\leq$10.5$\times$ & \second{71.0\,{\scriptsize(10.5$\times$)}} & -- & 53.0\,{\scriptsize(10.5$\times$)} & -- \\
    RoboBrain2.5-4B~\cite{baairobobrain2026} & -- & 69.0\,{\scriptsize(0.9$\times$)} & 57.4\,{\scriptsize(8.5$\times$)} & \second{65.0\,{\scriptsize(0.8$\times$)}} & 63.8 \\
    Vlaser-2B~\cite{yang2026vlaser} & $\leq$10.5$\times$ & \first{74.5\,{\scriptsize(5.6$\times$)}} & 63.1\,{\scriptsize(5.6$\times$)} & 50.0\,{\scriptsize(5.6$\times$)} & 62.5 \\
    RynnBrain1.1-2B~\cite{damo2026rynnbrain11} & $\leq$32.2$\times$ & \third{69.7\,{\scriptsize(0.9$\times$)}} & \third{70.5\,{\scriptsize(8.5$\times$)}} & \first{67.3\,{\scriptsize(3.3$\times$)}} & \first{69.2} \\
    \method-3B & 1.0$\times$ & \second{71.0\,{\scriptsize(2.0$\times$)}} & \first{74.8\,{\scriptsize(2.0$\times$)}} & \third{58.3\,{\scriptsize(2.0$\times$)}} & \second{68.0} \\
    \method-5B & 1.0$\times$ & 69.2\,{\scriptsize(2.0$\times$)} & \second{73.8\,{\scriptsize(2.0$\times$)}} & 57.5\,{\scriptsize(2.0$\times$)} & \third{66.8} \\
    \midrule
    \multicolumn{6}{l}{\textit{At our seen pixel budget}} \\
    Vlaser-2B~\cite{yang2026vlaser} & $\leq$10.5$\times$ & \third{72.0\,{\scriptsize(0.8$\times$)}} & 59.8\,{\scriptsize(0.8$\times$)} & 45.0\,{\scriptsize(0.8$\times$)} & 58.9 \\
    RynnBrain1.1-2B~\cite{damo2026rynnbrain11} & $\leq$32.2$\times$ & 70.3\,{\scriptsize(1.1$\times$)} & \third{63.1\,{\scriptsize(1.1$\times$)}} & \second{55.3\,{\scriptsize(1.1$\times$)}} & \third{62.9} \\
    \method-3B & 1.0$\times$ & \first{73.7\,{\scriptsize(1.0$\times$)}} & \second{73.3\,{\scriptsize(1.0$\times$)}} & \first{57.0\,{\scriptsize(1.0$\times$)}} & \first{68.0} \\
    \method-5B & 1.0$\times$ & \second{72.5\,{\scriptsize(1.0$\times$)}} & \first{73.6\,{\scriptsize(1.0$\times$)}} & \third{53.6\,{\scriptsize(1.0$\times$)}} & \second{66.6} \\
    \bottomrule
  \end{tabular}}
  \caption{Pointing accuracy (\%) on Where2Place (W2P), RoboSpatial-Home (RoboSp.), and RefSpatial-Bench (RefSp.). Train and (k$\times$) give the training and evaluation input resolution relative to ours (0.25 MP). $^*$Copied from the paper.}
  \label{tab:free_space_2d_shortlist_5b}
\end{table}

\myParagraph{Evaluation setup and baselines} 
We test whether 3D GMM predictions from a 3D multi-view model can be used to point to objects and free regions in a single view, given our unifying loss formulation. We compare against available state-of-the-art methods of comparable size in the standard spatial pointing benchmarks RoboSpatial-Home~\cite{song2025robospatial}, RefSpatial-Bench~\cite{zhou2025roborefer}, and Where2Place~\cite{yuan2024robopoint} using their respective evaluation protocols with RoboSpatial using \textit{any of the 2 points in the mask} and others using \textit{fractions of points in the mask}. %
We convert our 3D density into a 2D point by projecting our density into the image, keeping 60\% HDR, and answer with the densest point of the heaviest DBSCAN cluster (and of the second-heaviest for RoboSpatial).

\myParagraph{Results} 
Trained with up to 10.5--32.2$\times$ lower resolution than the pointing baselines and while learning to output 3D geometry instead of 2D points, \method achieves the best RoboSpatial-Home grounding accuracy (74.8) and the second-best average (68.0) among comparably sized models at their own resolution (\cref{tab:free_space_2d_shortlist_5b}). At our input resolution of 0.25 MP, \method leads every benchmark and the average by 5.1 points, and it improves over its base Qwen3-VL models on all three benchmarks. We attribute this strong performance to our unified 2D anchored 3D prediction architecture and our ability, through the projected image 2D loss, to train on 2D pointing data.

\section{Conclusion}
\label{sec:conclusion}
We presented \method, a multimodal large language model that grounds language in 3D as a density over the scene, being the first architecture to learn 3D free-space modeling along with 3D object referring and 2D pointing under a unified formulation. We created \engkit and generated 3.2M question density pairs (\dataset) and 1K manually curated test set to train and test our model. \method surpasses frontier MLLMs on 3D free-space grounding, sets a new state-of-the-art among multi-view RGB-only methods in 3D object referring, and achieves competitive performance in 2D pointing surpassing several specialized models trained at $\sim10\times$ higher resolution.
\ifarxiv\else\ifarxiv\section*{LLM Usage Statement}\else\section{LLM Usage Statement}\fi
We used Claude from Anthropic and Codex from OpenAI to assist in code development, monitoring experiments, and helping find errors and bugs in our code. We also used them to help with writing, organizing figures, rephrasing, and grammatical checks. All code, writing, and research are our own. We take full responsibility for the accuracy of the claims and correctness of the work.\fi
\newcommand{\paperreferences}{{
    \small
    \bibliographystyle{ieeenat_fullname}
    \bibliography{main}
}}
\ifarxiv\else\paperreferences\fi

\clearpage
\ifarxiv\else\setcounter{page}{1}\fi %
\ifarxiv
\twocolumn[\centering\Large\textbf{Supplementary Material}\vspace{1.0em}]
\else
\maketitlesupplementary
\fi
\setcounter{section}{0}
\renewcommand{\thesection}{\Alph{section}}
\renewcommand{\theHsection}{supp.\Alph{section}} %

This supplementary material\ifarxiv{} begins with our acknowledgements and LLM usage statement, and \fi  provides the ablations deferred from the main text (\cref{sec:supp_ablations}), results on 3D question answering and on 3D-token baselines without ground-truth meshes (\cref{sec:supp_results}), additional details on generating \dataset (\cref{sec:supp_dataset_generation}), on our architecture, losses, and training together with an analysis of the predicted mass (\cref{sec:supp_arch}), and on how we run and retrain the baselines (\cref{sec:supp_baselines}), as well as further qualitative results (\cref{sec:supp_qualitative}).

\ifarxiv
\section*{Acknowledgements}
We thank Nicolas Gorlo, Sachit Mahajan, Haochen Zhang, Andrew Jong, Mingqi Jiang, Ayush Jain, Darshil Jariwala, and Nikhil Keetha for insightful discussions.

\ifarxiv\section*{LLM Usage Statement}\else\section{LLM Usage Statement}\fi
We used Claude from Anthropic and Codex from OpenAI to assist in code development, monitoring experiments, and helping find errors and bugs in our code. We also used them to help with writing, organizing figures, rephrasing, and grammatical checks. All code, writing, and research are our own. We take full responsibility for the accuracy of the claims and correctness of the work.
\fi

\section{Model Ablations}
\label{sec:supp_ablations}
\myParagraph{Loss components} 3DGS learns to reconstruct photorealistic 3D scenes from 2D losses alone, but this does not carry over to our setting (\cref{tab:ablation_losses}). Trained with the image loss $\mathcal{L}_{2D}$ only, \method learns 2D pointing (70.0 on RoboSpatial-Home) but fails to ground in 3D (15.8/0.0 on free space), since our targets are probability densities that model neither occlusion nor appearance, making even multi-view supervision difficult. Adding the ray loss $\mathcal{L}_{1D}$ supervises depth directly and lifts free space from 15.8 to 30.3, yet it stays far from the 3D loss $\mathcal{L}_{3D}$, which alone gives the strongest 3D grounding (48.2/12.3 on free space and 55.6/31.9 on ScanRefer) but the weakest 2D pointing (64.3 on RoboSpatial-Home). Adding $\mathcal{L}_{2D}$, which compares prediction and ground truth in each camera's own frame and is thus insensitive to errors in the estimated intrinsics (\cref{sec:loss}), lifts 2D pointing to 72.3 at a small cost in 3D, and adding $\mathcal{L}_{1D}$ recovers most of that cost (47.0/11.3 and 55.4/31.1) while reaching the best 2D pointing (73.9). All three losses are thus needed for a model that grounds well in both 3D and 2D.
\begin{table}[!h]
  \centering
  \footnotesize
  \setlength{\tabcolsep}{3pt}
  \scalebox{0.95}{%
  \begin{tabular}{ccc cc cc c}
    \toprule
    \multicolumn{3}{c}{Losses} & \multicolumn{2}{c}{Free space} & \multicolumn{2}{c}{ScanRefer} & RoboSpatial \\
    \cmidrule(lr){1-3} \cmidrule(lr){4-5} \cmidrule(lr){6-7} \cmidrule(lr){8-8}
    $\mathcal{L}_{3D}$ & $\mathcal{L}_{2D}$ & $\mathcal{L}_{1D}$ & @0.6 & @0.33 & @0.25 & @0.5 & Context \\
    \midrule
               & \checkmark &            & 15.8 & 0.0 & 43.6 & 16.6 & 70.0 \\
               & \checkmark & \checkmark & 30.3 & 1.8 & 51.0 & 26.3 & 71.6 \\
    \checkmark &            &            & \textbf{48.2} & \textbf{12.3} & \textbf{55.6} & \textbf{31.9} & 64.3 \\
    \checkmark & \checkmark &            & 45.7 & 10.2 & 55.2 & 30.2 & 72.3 \\
    \checkmark & \checkmark & \checkmark & 47.0 & 11.3 & 55.4 & 31.1 & \textbf{73.9} \\
    \bottomrule
  \end{tabular}}
\caption{\textbf{Loss ablation.} \method-3B trained for 5K steps with each combination of the 3D, image, and ray losses. Metrics follow \cref{tab:free_space_3d,tab:object_grounding,tab:free_space_2d_shortlist_5b}, with no refinement.}
  \label{tab:ablation_losses}
\end{table}

\begin{figure}[!h]
  \centering
  \includegraphics[width=\linewidth]{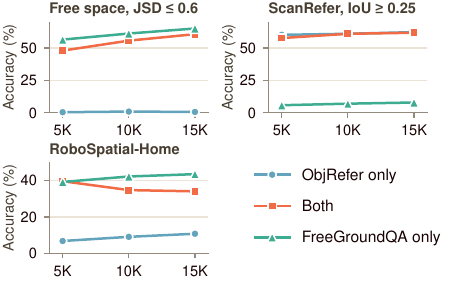}
  \caption{\textbf{Data ablation.} Accuracy over training steps of \method-3B on indoor scenes with 32 views and all losses, trained on object-referring data only (ObjRefer: ScanRefer, Nr3D, Sr3D, and Multi3DRefer), on \dataset only, or on both mixed equally. Metrics follow \cref{tab:free_space_3d,tab:object_grounding,tab:free_space_2d_shortlist_5b}, with no refinement.}
  \label{fig:supp_ablation_data}
\end{figure}

\myParagraph{Training data} To test whether free-space grounding needs dedicated data, and whether that data competes with object grounding, we train \method on object-referring data only (ScanRefer, Nr3D, Sr3D, and Multi3DRefer), on \dataset only, and on an even mix of the two (\cref{fig:supp_ablation_data}). The model trained on object referring alone never learns to ground free space (below 1\% at JSD 0.6 throughout training), even though it learns where the objects are, highlighting the need for \dataset. The mixed model starts slightly behind the object-only model on ScanRefer (57.7 vs.\ 60.2 at 5K steps) and matches it by 10K steps (61.0 for both), although it sees half as many object-referring questions. Thus, mixing the two does not come at the expense of object grounding, showing that the two tasks are compatible. Finally, \dataset (without any 2D training) demonstrates strong transfer to 2D pointing, reaching 34 to 44 on RoboSpatial-Home compared to 7 to 11 for the object-only model.

\myParagraph{GFM fusion} To verify that the model learns to use the GFM features beyond anchoring on its estimated geometry, we compare the full model, which fuses them into the visual tokens and the DeepStack features, with variants that fuse them into the visual tokens only or not at all (\cref{tab:ablation_architecture}). Without fusion, free space drops from 47.0 to 40.5 and ScanRefer from 55.4/31.1 to 53.5/27.4. Fusing into the visual tokens recovers most of this gap, and fusing into the DeepStack features as well consistently gives the best results.
\begin{table}[!h]
  \centering
  \footnotesize
  \setlength{\tabcolsep}{3pt}
  \scalebox{0.95}{%
  \begin{tabular}{l cc cc c}
    \toprule
    & \multicolumn{2}{c}{Free space} & \multicolumn{2}{c}{ScanRefer} & RoboSpatial \\
    \cmidrule(lr){2-3} \cmidrule(lr){4-5} \cmidrule(lr){6-6}
    GFM fused into & @0.6 & @0.33 & @0.25 & @0.5 & Context \\
    \midrule
    None & 40.5 & 7.6 & 53.5 & 27.4 & 68.0 \\
    Visual tokens $V$ & 45.0 & 10.4 & 55.0 & 30.4 & 69.5 \\
    $V$ and DeepStack features & \textbf{47.0} & \textbf{11.3} & \textbf{55.4} & \textbf{31.1} & \textbf{73.9} \\
    \bottomrule
  \end{tabular}}
\caption{\textbf{GFM fusion ablation.} \method-3B trained for 5K steps. Without fusion, the GFM still provides depth to the decoder and the losses. Metrics follow \cref{tab:free_space_3d,tab:object_grounding,tab:free_space_2d_shortlist_5b}, with no refinement.}
  \label{tab:ablation_architecture}
\end{table}

\begin{table*}[t]
  \centering
  \footnotesize
  \setlength{\tabcolsep}{3pt}
  \begin{tabular}{l c cccccc l ccccc cc}
    \toprule
    & & \multicolumn{6}{c}{Privileged inputs} & & \multicolumn{5}{c}{ScanQA} & \multicolumn{2}{c}{SQA3D} \\
    \cmidrule(lr){3-8} \cmidrule(lr){10-14} \cmidrule(lr){15-16}
    Method & Size & Pose & Depth & Intr. & PC & Mesh/BEV & Prop. & Grounding & C & B-4 & M & R & EM & EM & EM-R \\
    \midrule
    \multicolumn{16}{l}{\textit{Up to 3B}} \\
    ScanQA~\cite{azuma2022scanqa} & -- & \checkmark & \checkmark & \checkmark & \checkmark &  &  & Detector & 64.9 & 10.1 & 13.1 & 33.3 & 21.1 & -- & -- \\
    SQA3D~\cite{ma2023sqa3d} & -- &  &  &  & \checkmark &  &  & None & -- & -- & -- & -- & -- & 47.2 & -- \\
    3D-LLM~\cite{hong20233dllm} & 3B & \checkmark & \checkmark & \checkmark & \checkmark & \checkmark &  & Text coords & 74.5 & 12.9 & 15.1 & 37.5 & 21.2 & 49.8 & -- \\
    UniVLG~\cite{jain2025univlg} & 0.6B & \checkmark & \checkmark & \checkmark &  &  &  & 3D decoder & 78.5 & -- & 15.2 & 40.0 & 25.7 & 50.2$^\dagger$ & -- \\
    V-LynX~\cite{park2026vlynx} & 0.5B &  & \checkmark &  &  &  &  & None & 87.1 & \textbf{14.3} & 17.2 & 43.8 & 26.4 & 52.2 & 54.2 \\
    Qwen3D~\cite{lin2026qwen3d} & 3B & \checkmark & \checkmark & \checkmark &  &  &  & 3D decoder & 93.4 & -- & 18.3 & 45.7 & 26.6 & 55.8 & -- \\
    V-LynX~\cite{park2026vlynx} & 3B &  & \checkmark &  &  &  &  & None & -- & -- & -- & -- & -- & \textbf{59.7} & 60.0 \\
    \method & 3B &  &  &  &  &  &  & Density & \textbf{95.5} & 13.6 & \textbf{18.6} & \textbf{47.2} & \textbf{28.6} & 58.3 & \textbf{60.4} \\
    \midrule
    \multicolumn{16}{l}{\textit{4B to 6B}} \\
    Spatial-MLLM~\cite{wu2025spatialmllm} & 4B &  &  &  &  &  &  & None & 91.8 & 14.8 & 18.4 & 45.0 & 26.3 & 55.9 & 58.7 \\
    V-LynX~\cite{park2026vlynx} & 4B &  & \checkmark &  &  &  &  & None & -- & -- & -- & -- & -- & 61.1 & 63.5 \\
    Stream3D-VLM~\cite{yu2026stream3dvlm} & 4B &  &  &  &  &  &  & Unspec. & \textbf{102.6} & 16.6 & \textbf{19.5} & 47.9 & 29.2 & -- & -- \\
    \method & 5B &  &  &  &  &  &  & Density & 100.9 & \textbf{16.7} & \textbf{19.5} & \textbf{49.1} & \textbf{30.2} & \textbf{61.4} & \textbf{64.0} \\
    \midrule
    \multicolumn{16}{l}{\textit{7B to 10B}} \\
    Spatial 3D-LLM~\cite{wang2025spatial3dllm} & 7B &  &  &  & \checkmark &  &  & Text coords & 82.5 & 13.9 & 16.8 & 39.1 & -- & 46.2 & -- \\
    SPAR~\cite{zhang2025spar} & 8B & \checkmark$^g$ &  & \checkmark$^g$ &  &  & \checkmark$^g$ & Text coords & 90.7 & 15.3 & -- & -- & 27.7 & 58.1 & -- \\
    Chat-Scene++~\cite{huang2026chatscenepp} & 7B & \checkmark & \checkmark & \checkmark & \checkmark &  & \checkmark & Proposals & 93.5 & 18.4 & -- & -- & -- & 55.8 & 58.5 \\
    Qwen3D~\cite{lin2026qwen3d} & 7B & \checkmark & \checkmark & \checkmark &  &  &  & 3D decoder & 96.1 & -- & 19.0 & 46.6 & 27.3 & 56.8 & -- \\
    GPT4Scene~\cite{qi2026gpt4scene} & 7B & \checkmark &  & \checkmark &  & \checkmark & \checkmark & Proposals & 96.3 & 15.5 & 18.9 & 46.5 & 28.2 & 60.6 & 63.3 \\
    LLaVA-4D~\cite{zhou2026llava4d} & 7B &  &  &  &  &  &  & Text coords & 97.8 & 17.9 & 21.2 & -- & -- & -- & -- \\
    VLM-3R~\cite{fan2026vlm3r} & 7B &  &  &  &  &  &  & None & 101.9 & 15.5 & 19.7 & 49.1 & -- & 60.7 & 63.4 \\
    Video-3D LLM~\cite{zheng2025video3dllm} & 7B & \checkmark & \checkmark & \checkmark &  &  & \checkmark$^g$ & Proposals & 102.1 & 16.2 & 19.8 & 49.0 & 30.1 & 58.6 & -- \\
    GS-Reasoner~\cite{chen2026gsreasoner} & 7B & \checkmark & \checkmark & \checkmark & \checkmark &  &  & Text coords & 102.6 & 16.2 & 19.8 & 49.2 & 29.9 & 59.9 & -- \\
    Omni-View~\cite{hu2026omniview} & 7B &  &  &  &  &  & \checkmark$^g$ & Text coords & 103.0 & 16.2 & 20.1 & 49.0 & 29.5 & 59.2 & 61.9 \\
    LLaVA-3D~\cite{zhu2025llava3d} & 7B & \checkmark & \checkmark & \checkmark &  &  & \checkmark$^g$ & 3D decoder & 103.1 & 16.4 & 20.8 & 49.6 & 30.6 & 60.1 & -- \\
    Stream3D-VLM~\cite{yu2026stream3dvlm} & 8B &  &  &  &  &  &  & Unspec. & 104.5 & 17.8 & 21.0 & 50.2 & 30.9 & -- & -- \\
    Reg3D~\cite{zheng2026reg3d} & 7B & \checkmark$^g$ &  &  &  &  & \checkmark$^g$ & Text coords & 104.7 & 18.3 & 20.2 & 49.1 & 30.3 & 60.0 & 62.9 \\
    3DRS~\cite{huang20253drs} & 7B & \checkmark & \checkmark & \checkmark &  &  & \checkmark$^g$ & Proposals & 104.8 & 17.2 & 20.5 & 49.8 & 30.3 & 60.6 & -- \\
    VLM$^2$~\cite{liu2026memory} & 7B &  &  &  &  &  &  & None & 105.5 & 17.7 & 20.5 & 50.3 & 30.7 & 60.4 & -- \\
    VEGA-3D~\cite{wu2026vega3d} & 8.3B & \checkmark & \checkmark & \checkmark &  &  & \checkmark$^g$ & Proposals & 106.3 & -- & -- & -- & 30.4 & 61.3 & -- \\
    3D-R1~\cite{huang20253dr1} & 7B &  & \checkmark &  & \checkmark &  &  & 3D decoder & 106.5 & 17.8 & \textbf{22.1} & \textbf{51.2} & -- & -- & -- \\
    Ross3D~\cite{wang2025ross3d} & 7B & \checkmark & \checkmark & \checkmark &  &  & \checkmark$^g$ & Proposals & 107.0 & 17.9 & 20.9 & 50.7 & 30.8 & 63.0 & 65.7 \\
    V-LynX~\cite{park2026vlynx} & 7B &  & \checkmark &  &  &  &  & None & 107.4 & 16.7 & 20.8 & 50.3 & 29.7 & 60.5 & 62.6 \\
    SmartMage~\cite{zhang2026smartmage} & 8B & \checkmark & \checkmark & \checkmark & \checkmark & \checkmark & \checkmark & Proposals & 107.6 & 17.5 & 19.0 & 47.1 & \textbf{32.6} & 66.8 & \textbf{71.8} \\
    Imagine3D-LLM~\cite{jung2026imagine3dllm} & 7B &  &  &  &  &  &  & Unspec. & \textbf{109.3} & \textbf{20.5} & 21.3 & 49.7 & 29.9 & 63.8 & 66.4 \\
    SR-3D~\cite{cheng2026sr3d} & 8B & \checkmark & \checkmark & \checkmark &  &  &  & None & \textbf{109.3} & 18.1 & 21.2 & \textbf{51.2} & 30.4 & 62.2 & -- \\
    OneCanvas~\cite{baranowski2026onecanvas} & 8B & \checkmark & \checkmark & \checkmark &  &  &  & None & -- & -- & -- & -- & -- & 65.3$^\ddagger$ & 68.4$^\ddagger$ \\
    OneCanvas & 9B & \checkmark & \checkmark & \checkmark &  &  &  & None & -- & -- & -- & -- & -- & \textbf{67.2$^\ddagger$} & -- \\
    \bottomrule
  \end{tabular}
  \caption{\textbf{3D question answering.} $^g$for grounding only. C: CIDEr, B-4: BLEU-4, M: METEOR, R: ROUGE-L. Best per group in bold. $^\dagger$SQA3D validation split. $^\ddagger$Also given the ground-truth agent position.}
  \label{tab:qa_by_size}
\end{table*}

\section{Additional Results}
\label{sec:supp_results}
\subsection{Question Answering}
\label{sec:supp_qa}
We also evaluate \method on 3D question answering with ScanQA~\cite{azuma2022scanqa} and SQA3D~\cite{ma2023sqa3d} using established metrics. Even though \method has no QA-specific component and ScanQA and SQA3D make up under 5\% of the questions it trains on, it is the best model of its size on most metrics without any privileged inputs at inference (\cref{tab:qa_by_size}). 

\subsection{3D-Token Baselines Without Ground-Truth Meshes}
\label{sec:supp_no_mesh}
Methods that ground in positioned 3D tokens predict on the reconstructed ScanNet mesh from which the ground-truth boxes are computed (\cref{tab:object_grounding}). To measure what this privileged geometry contributes, we evaluate the strongest of them without proposal refinement, UniVLG~\cite{jain2025univlg}, without snapping its predictions to the mesh, and with estimated geometry. We give the method our benefit of DBSCAN clustering to remove noisy points before boxing the prediction. On ScanRefer (\cref{tab:supp_no_mesh}), its accuracy drops from 63.5 and 56.4 at IoU 0.25 and 0.5 to 56.9 and 38.6 with ground-truth depth and poses, and to 53.5 and 33.4 with estimated geometry (using the same prediction to GT frame alignment as ours), much below the 63.5 and 40.4 of \method without proposal refinement. Qwen3D~\cite{lin2026qwen3d} shows the same trends.

\begin{table}[t]
  \centering
  \footnotesize
  \setlength{\tabcolsep}{3pt}
  \begin{tabular}{@{}l cc cc cc@{}}
    \toprule
    & \multicolumn{2}{c}{GT mesh} & \multicolumn{2}{c}{GT depth, poses} & \multicolumn{2}{c}{Pi3X Estim.} \\
    \cmidrule(lr){2-3} \cmidrule(lr){4-5} \cmidrule(lr){6-7}
    Method & @0.25 & @0.5 & @0.25 & @0.5 & @0.25 & @0.5 \\
    \midrule
    UniVLG~\cite{jain2025univlg} & 63.5 & 56.4 & 56.9 & 38.6 & 53.5 & 33.4 \\
    Qwen3D-7B~\cite{lin2026qwen3d} & 62.8 & 54.7 & 55.1 & 33.5 & 51.4 & 28.7 \\
    \method-3B & -- & -- & -- & -- & 61.7 & 38.2 \\
    \method-5B & -- & -- & -- & -- & \textbf{63.5} & \textbf{40.4} \\
    \bottomrule
  \end{tabular}
\caption{\textbf{3D-token baselines without ground-truth geometry.} ScanRefer accuracy (\%) at IoU 0.25 and 0.5. GT mesh results are published and snap predictions to the ground-truth mesh. All scores use no proposal refinement.}
  \label{tab:supp_no_mesh}
\end{table}

\section{\dataset Generation}
\label{sec:supp_dataset_generation}
\begin{figure*}[t]
  \centering
  \includegraphics[width=0.95\textwidth]{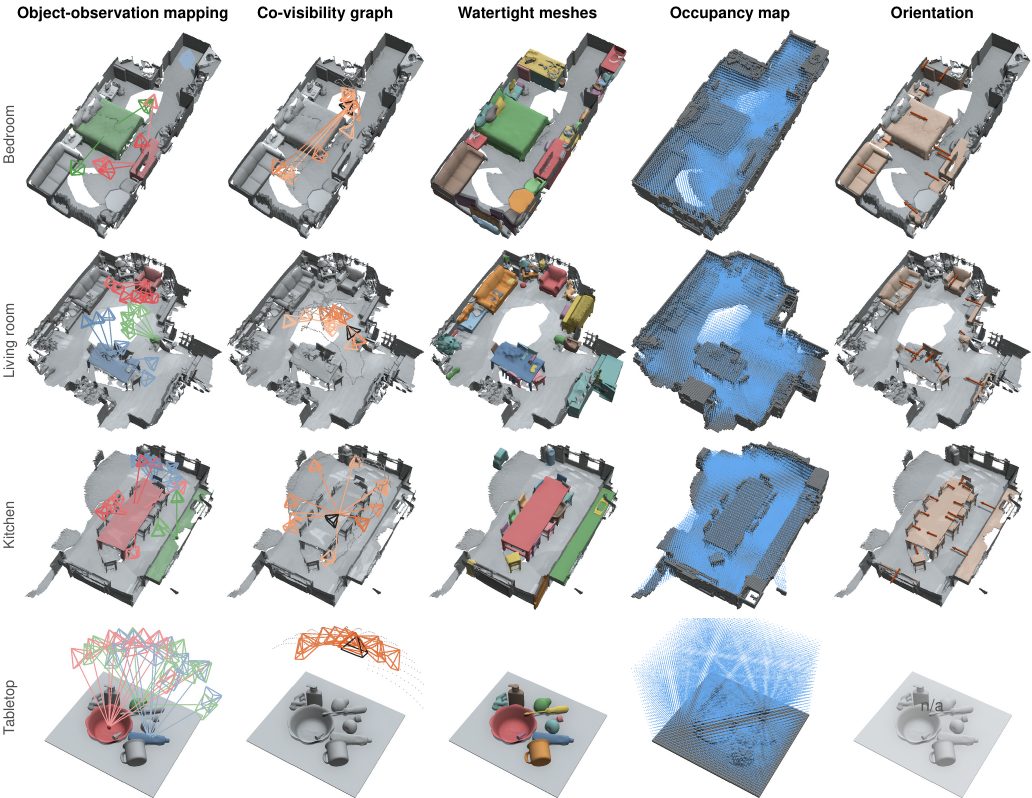}
  \caption{\textbf{Scene pre-processing products} (\cref{sec:supp_preprocessing}) for three ScanNet rooms and a GraspNet tabletop. The object-observation mapping $\Phi$ links three objects to their kept views, and the co-visibility graph links a root view (black) to its most co-visible views. The occupancy map shows occupied voxels in gray and free voxels in blue, and arrows mark object fronts. Geometry above 1.1\,m is cut for illustration.}
  \label{fig:supp_preprocessing}
\end{figure*}

This section provides additional details on generating \dataset beyond \cref{sec:scene_processing,sec:freeSpaceAnnotations}, on scene pre-processing (\cref{sec:supp_preprocessing}), relation regions (\cref{sec:supp_engkit_details}), modifiers and subspace filters (\cref{sec:supp_modifiers}), and GMM fitting (\cref{sec:supp_gmm_fitting}).

\subsection{Scene Pre-Processing}
\label{sec:supp_preprocessing}
Before generating questions, we process each scene, given its posed RGB-D views and annotated 3D model, into the products shown in \cref{fig:supp_preprocessing}. We describe the stages in the order they run.

\begin{figure}[t]
  \centering
  \includegraphics[width=\linewidth]{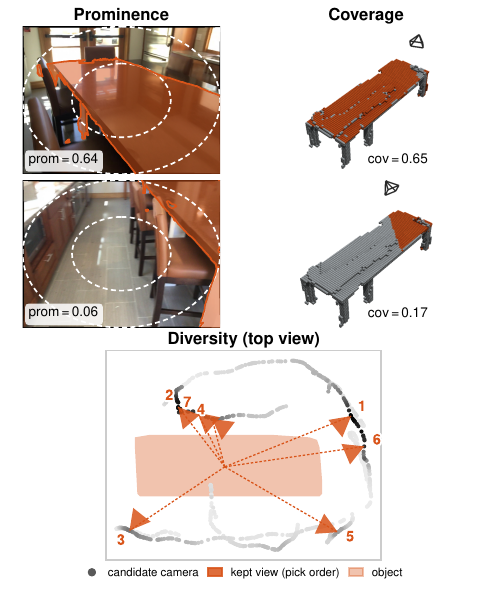}
  \caption{\textbf{Choosing views for the object-observation mapping} (\cref{eq:supp_view_scores,eq:supp_view_selection}). Prominence weights the object's mask by a Gaussian centered on the image (1 and 2 standard deviations dashed). Coverage is the share of the object's voxels seen in the image (orange) among those seen in any image (gray). The top view shows every candidate camera, darker for higher quality, and the 7 diverse views kept for this table.}
  \label{fig:supp_view_scoring}
\end{figure}

\myParagraph{Object-observation mapping} Several stages need the views that show each object well, to describe the object, to reconstruct its mesh, and to place observers for observer-frame questions. We select these views by three criteria. A view should show the object large and near the image center, since an object cut off by the image border or covering only a few pixels is hard to recognize and describe. It should also see a large portion of the object, since a close-up of one part can fill the image without context of the entire object. Finally, the selected views should be diverse, looking at the object from different directions instead of repeating similar visual information. We render instance masks and depth for every view from the annotated scene and measure the first two criteria for an object $o$ in an image $I$ as its prominence and coverage,
\begin{equation}
  \begin{gathered}
    \mathrm{prom}(o,I) = \sum_{\mathbf{u} \in \mathcal{M}_o(I)} g(\mathbf{u}), \\
    \mathrm{cov}(o,I) = \frac{|\mathcal{V}_o(I)|}{\big|\bigcup_{J} \mathcal{V}_o(J)\big|},
  \end{gathered}
  \label{eq:supp_view_scores}
\end{equation}
where $\mathcal{M}_o(I)$ is the object's mask in $I$, $g$ is a Gaussian centered on the image with a standard deviation of a quarter of each image side, normalized to sum to one, and $\mathcal{V}_o(I)$ is the set of the object's 5\,cm voxels observed in $I$. Their product $\eta(o,I) = \mathrm{prom}(o,I)\,\mathrm{cov}(o,I)$ rates an image on both. Among the images with $\mathrm{prom}(o,I) \geq 0.02$, the kept views $\Phi(o)$ start with the image of highest $\eta(o,I)$, and we then repeatedly add the image that best combines quality with diversity,
\begin{equation}
  I^{*} = \operatorname*{arg\,max}_{I \notin \Phi(o)} \big(1 - \cos\psi_I\big)\, \eta(o,I)^{3},
  \label{eq:supp_view_selection}
\end{equation}
where $\psi_I$ is the smallest angle, at the object's center (the mean of its observed voxels), between the camera of $I$ and the camera of a kept view, so that $1 - \cos\psi_I$ favors images that see the object from a new direction. Raising $\eta$ to the third power keeps diversity from outweighing a poor view. We stop once $\Phi(o)$ holds ten views or the best candidate lies within $10^\circ$ of a kept view, since closer views add little (\cref{fig:supp_view_scoring}). This gives the object-observation mapping $\Phi$ of \cref{sec:scene_processing}.

\myParagraph{Co-visibility graph} During training, a question with fewer than 16 context views has a high likelihood of drawing disjoint views if drawn uniformly, which is out of distribution for a GFM, so we sample co-visible views of a relevant view instead. We measure the overlap of view $a$ with view $b$ as the share of $a$'s pixels, on a $64 \times 64$ grid, whose back-projected points land in $b$ at a depth consistent with $b$, so that occluded points do not count. We keep the edges above 1\% and sample context views by walking this directed graph from a relevant view, moving to each next view with probability proportional to its overlap.

\myParagraph{Object descriptions} LLM $\mathcal{A}$ describes each object from its views in $\Phi$ with a caption and attributes from a fixed vocabulary of color, material, finish, texture, and pattern, which the generator samples to name the anchor (\eg ``the brown leather couch'').

\myParagraph{Object meshes} A scan covers only the observed surface of an object, so targets extracted from it are often incomplete and form hollow shells (\cref{fig:supp_object_gmm}). We therefore reconstruct each object with ShapeR~\cite{siddiqui2026shaper} from its views in $\Phi$ and its scanned points, align the reconstruction to the scan with ICP, and discard reconstructions that remain poorly aligned. We then alpha-wrap each mesh~\cite{alliez2024cgalalphawrap} into a watertight mesh and sample points inside it, which join the object's scanned points to form its object-referring target (\cref{sec:supp_gmm_fitting}).

\myParagraph{Occupancy map} We compute relation regions and subspaces on a voxel occupancy map $\Omega$ with 5\,cm voxels. Instead of instantiating a free dense volume encompassing the scene, which can add free cells beyond what was observed, we cast a ray through every depth pixel of every view, marking voxels where the ray passed as free with weight -1 and marking the voxel at the ray's end as occupied with weight 5. Voxels with a positive total are occupied, those with a negative total are free, and those where no ray reaches stay unobserved. Since depth only sees the surfaces of objects, we finally mark every voxel inside an alpha-wrapped object mesh as occupied.

\myParagraph{Semantic orientation} Object-frame questions need an object's front, which only some objects have. We take each object's front direction from its Scan2CAD alignment~\cite{avetisyan2019scan2cad}, and $\mathcal{A}$ judges from crops of the object in its views whether the object has a meaningful front. Together with gravity, the front defines the object frame, with \emph{in front of} and \emph{behind} along the front, \emph{left of} and \emph{right of} perpendicular to it, and \emph{above} and \emph{below} along gravity, so an object without a front, such as a round table, cannot instantiate an intrinsic orientation question.

\myParagraph{Tabletop scenes} GraspNet~\cite{fang2020graspnet} provides a model of every object, which we use in place of ShapeR meshes. With no scanned room, we build the occupancy map at 1\,cm from the object models resting on the table, marking their interiors and the table's top voxel layer as occupied and a box above the table as free. Tabletop objects have no annotated orientation, so their questions use the observer frame only.

\begin{figure}[t]
  \centering
  \includegraphics[width=\linewidth]{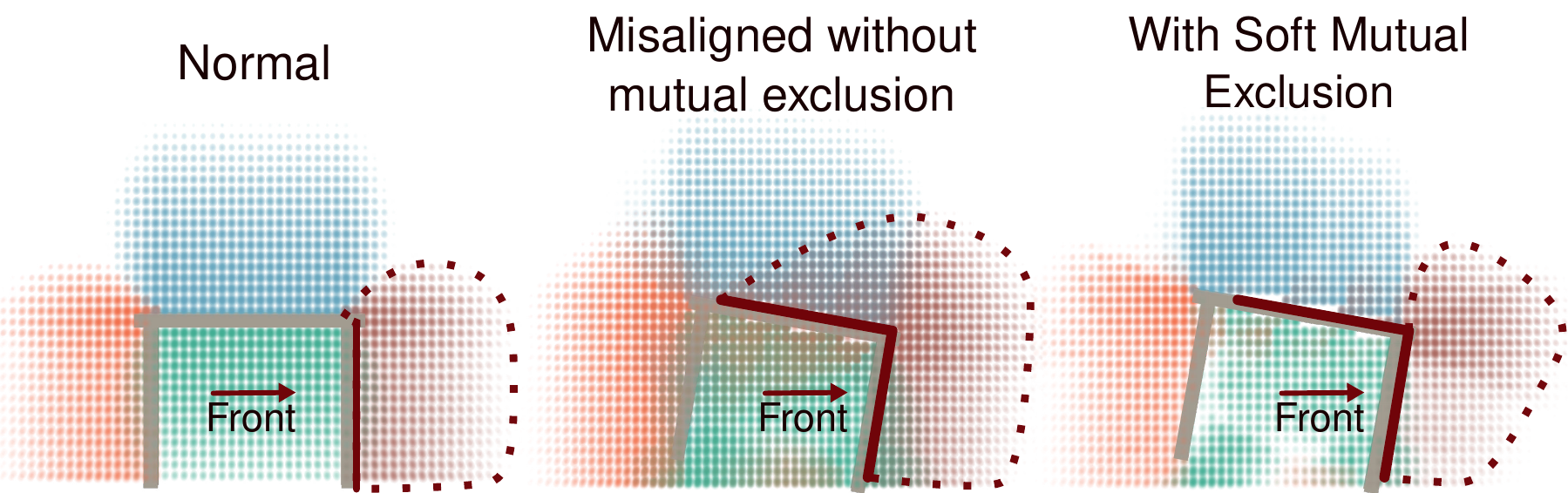}
  \caption{\textbf{Soft mutual exclusion.} A misaligned front orientation (middle) spills the \emph{front} region into other directions, and soft mutual exclusion (right) keeps the regions apart.}
  \label{fig:supp_exclusion}
\end{figure}

\begin{figure}[t]
  \centering
  \includegraphics[width=\linewidth]{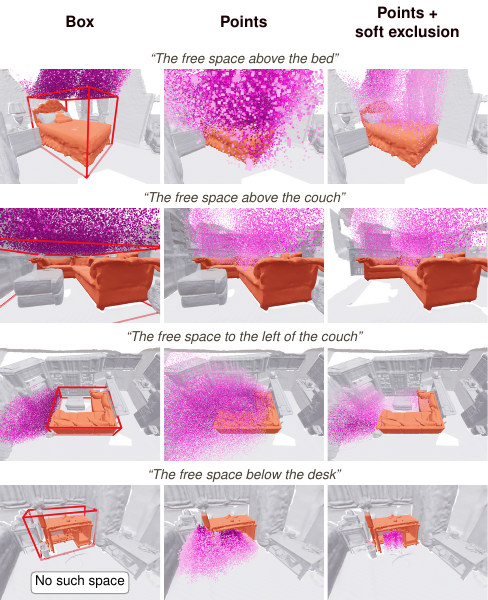}
  \caption{\textbf{Point cloud vs.\ box.} Regions computed from the tightest upright box around the anchor (Box), from rays cast from its points (Points), and from its points with soft mutual exclusion, drawn as in \cref{fig:supp_modifiers_projective}. A box misplaces the regions above the bed and the couch and leaves none below the desk, points alone sometimes spill into neighboring directions, and adding soft mutual exclusion achieves the best of both.}
  \label{fig:supp_box_vs_points}
\end{figure}

\subsection{Additional \engkit Details}
\label{sec:supp_engkit_details}
\begin{figure*}[t]
  \centering
  \includegraphics[width=\textwidth]{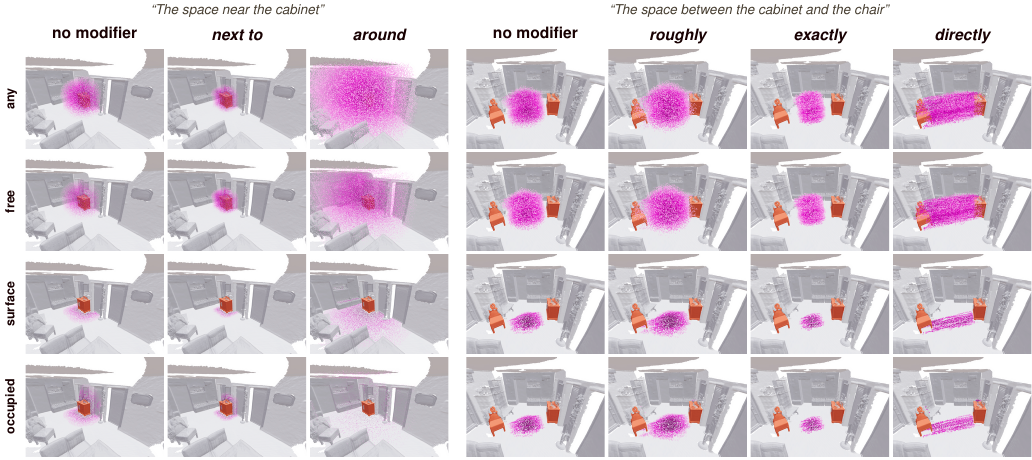}
  \caption{\textbf{\engkit modifiers and subspace filters for \emph{near} and \emph{between}.} Regions colored by score from light (low) to dark (high), with the anchor in orange.}
  \label{fig:supp_modifiers_near_between}
\end{figure*}

\begin{figure*}[t]
  \centering
  \includegraphics[width=0.9\textwidth]{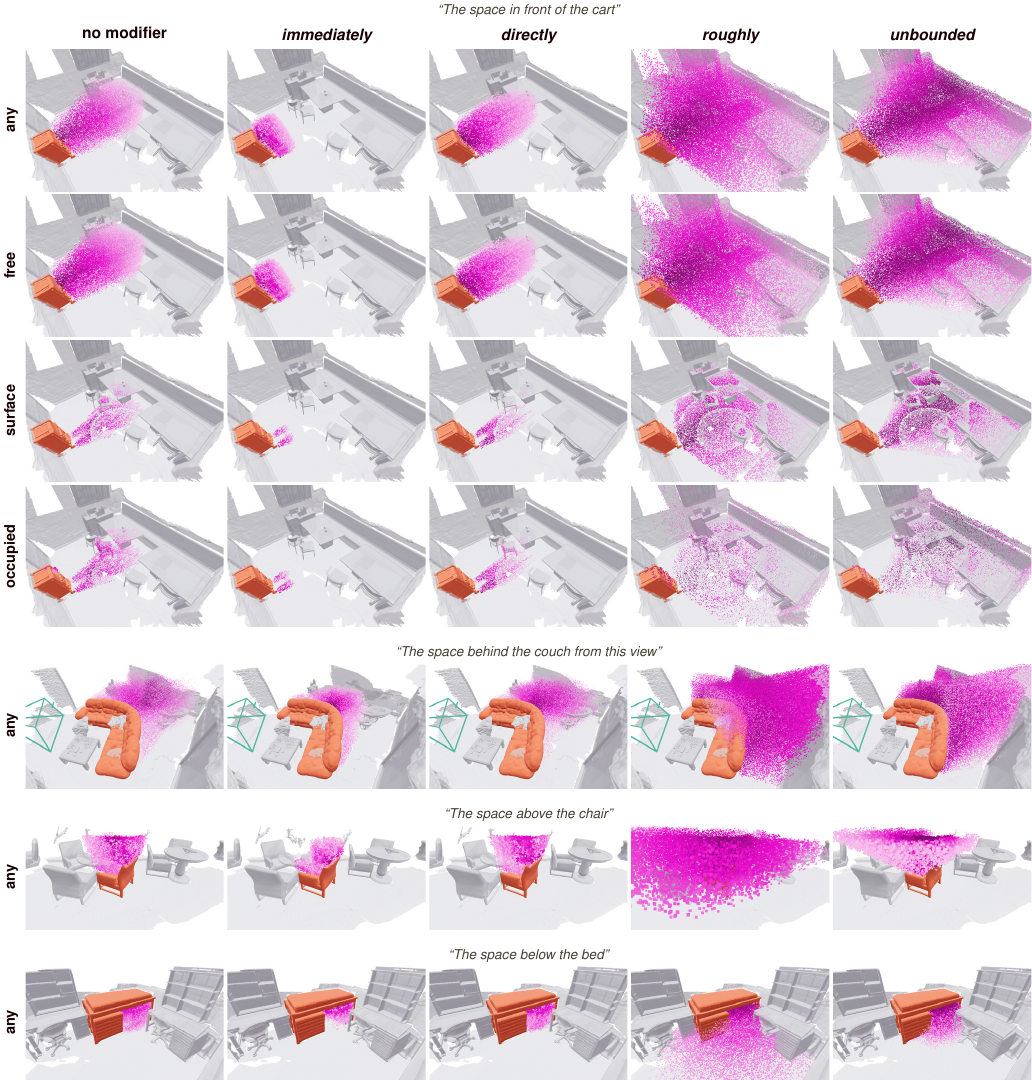}
  \caption{\textbf{\engkit modifiers and subspace filters for projective relations.} Regions colored by score from light (low) to dark (high), with the anchor in orange.}
  \label{fig:supp_modifiers_projective}
\end{figure*}

\myParagraph{Point cloud instead of bounding box} While previous works like RoboSpatial~\cite{song2025robospatial} use an object's box to generate free surfaces around it, we use the finer geometry of the object's point cloud. \Cref{fig:supp_box_vs_points} illustrates how the use of boxes can fail to capture many volumes (\eg, under the desk) or misplace the region (\eg, above the bed or the L-shaped sofa). However, using the point cloud can also lead to undesirable regions being highlighted, particularly for highly non-convex objects, but also when the object's geometry is slightly misaligned with its orientation, pushing our algorithm to highlight the wrong surfaces as facing the relation's direction (\cref{fig:supp_exclusion}). To solve this, we use a \emph{soft mutual exclusion} heuristic to suppress overlapping regions. We reduce each direction's score by that of its strongest competitor in the same frame, \ie, the best alternative description of the voxel. ~\cite{franklin1995parsing}:
\begin{equation}
\tilde{\rho}_{o,\mathbf{e}}(\mathbf{x}) = \rho_{o,\mathbf{e}}(\mathbf{x}) - \max_{\mathbf{e}' \neq \mathbf{e}} \varepsilon_{\mathbf{e}\mathbf{e}'}\, \rho_{o,\mathbf{e}'}(\mathbf{x}),
\label{eq:exclusion}
\end{equation}
where $\varepsilon_{\mathbf{e}\mathbf{e}'}$ is 0.9 for the opposite direction and 0.4 for adjacent ones.

\myParagraph{Observer frame angles} An observer-relative question is asked from one of the views that show the anchor (\cref{sec:supp_preprocessing}). Since cameras usually look down at an angle, we project the camera's viewing direction onto the plane perpendicular to gravity and use it as the observer's heading. \emph{Behind} follows the heading and \emph{in front of} points back toward the observer, \emph{left of} and \emph{right of} are the observer's own left and right, and \emph{above} and \emph{below} follow gravity~\cite{levinson1996frames}. Projecting keeps the horizontal relations horizontal, where the raw viewing direction would tilt \emph{behind} into the floor. When an observer direction lies within $35^\circ$ of one of the anchor's own intrinsic directions, we snap to the anchor's direction instead.

\myParagraph{Between pairs} We pair every two anchors in a scene. Pairs that overlap along the line joining them and come within 0.2\,m of each other have no space between them and yield an empty region, which turns into a negative question. Finally, we remove the anchors' own voxels from the region, so it never covers either anchor.

\subsection{Modifiers and Subspace Filters}
\label{sec:supp_modifiers}

To add diversity and flexibility to the prompts, we vary each relation region with modifiers and subspace filters. \textbf{Modifiers} can be sampled when instantiating a question to adjust the region scores of \cref{eq:dir_score,eq:between} (e.g., \emph{roughly} lowers the decay rates to widen a region, \emph{immediately} raises them and keeps only voxels in line of sight of the anchor, and \emph{next to} decays \emph{near} faster). More generally, \emph{immediately}, \emph{directly}, and \emph{precisely} tighten a region, with \emph{directly} also keeping only voxels in line of sight, while \emph{roughly}, \emph{extended}, \emph{the whole}, \emph{unbounded}, and \emph{generally} widen it and weaken the soft mutual exclusion of \cref{sec:supp_engkit_details}, allowing a wide region to overlap its neighbors more. A question takes up to three modifiers, each worded with one of several synonyms. \emph{Between} has its own modifiers, \emph{roughly}, \emph{exactly}, and \emph{directly}, the last of which drops the midpoint term of \cref{eq:between} to keep a corridor between the anchors, and \emph{around} widens \emph{near} as \emph{next to} narrows it (\cref{fig:supp_modifiers_projective,fig:supp_modifiers_near_between}). \textbf{Subspace filters} can be sampled to restrict the regions to free space, occupied space, or horizontal surfaces (obtained via a convolution kernel over $\Omega$). When fewer than five voxels remain, the answer becomes the textual negative of \cref{sec:dataset_testet}.

\subsection{GMM Fitting}
\label{sec:supp_gmm_fitting}
\begin{figure*}[t]
  \centering
  \includegraphics[width=0.8\textwidth]{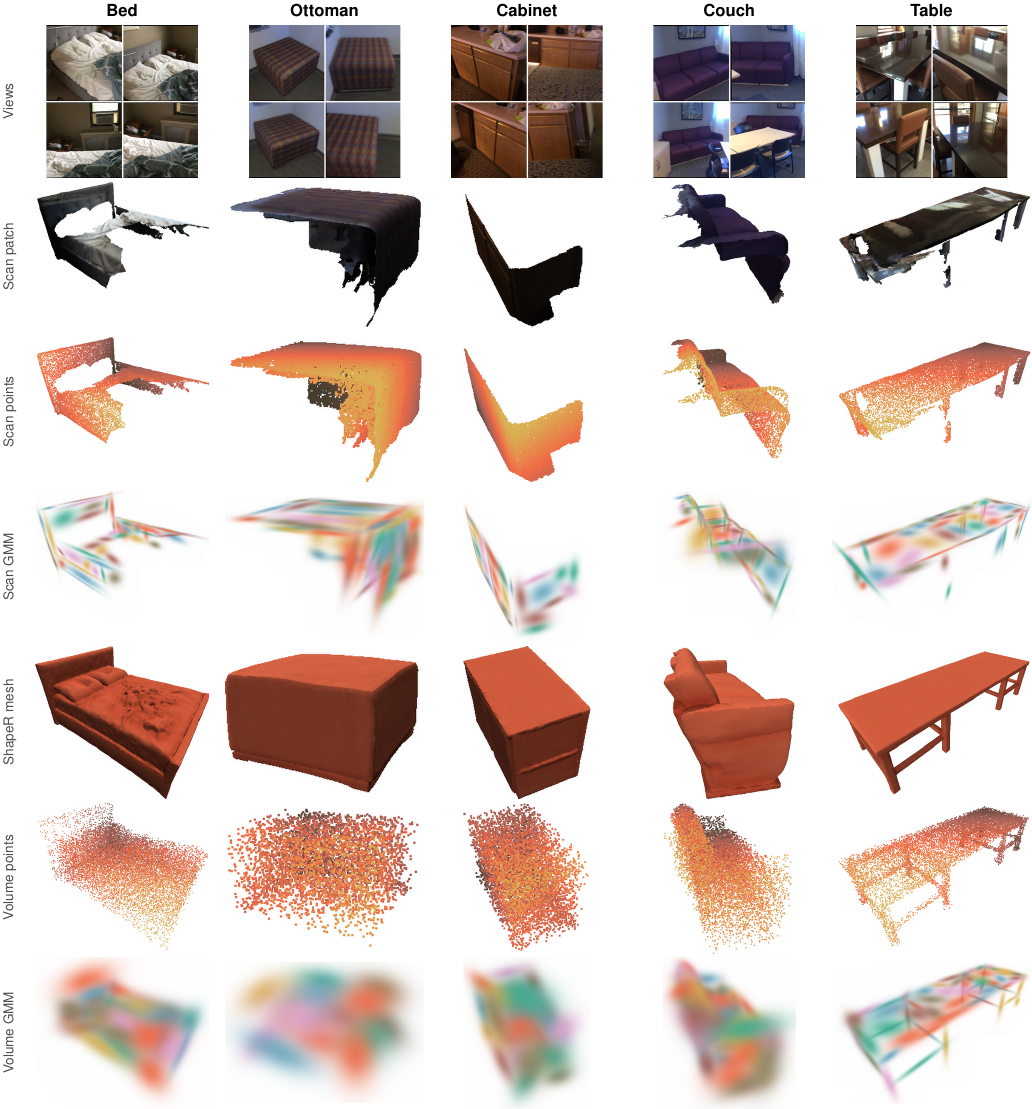}
  \caption{\textbf{The need for object mesh reconstruction and volume fitting.} The figure highlights how incomplete ScanNet scans yield incomplete surface points not suitable for learning volumes. A clean mesh predicted by ShapeR and alpha-wrapped to be watertight allows us to sample the full volume of an object and describe it with a GMM.}
  \label{fig:supp_object_gmm}
\end{figure*}

Since our losses only need samples from the ground truth (\cref{sec:loss}), we could train on the voxels or points of each target directly. However, we still compress every target into a GMM, since they typically use far less disk space than the voxels or points describe. We fit each target with weighted EM~\cite{dempster1977em} and choose its number of components by BIC~\cite{schwarz1978dimension}, since a fixed number would over-smooth large regions or waste components on small ones. We search from 1 to 100 components and weight the parameter term of BIC by 0.5. Free-space targets are fit to the centers of their kept voxels, weighted by their scores, with a covariance floor of $s^2/12$, the variance of a uniform density over a voxel of side $s$ (Not adding the covariance floor pushed EM to fit stacked sheets of Gaussians perfectly aligned with the voxel grid). Object targets are fit to the object's scanned points together with the points sampled inside its alpha-wrapped mesh (\cref{sec:supp_preprocessing}), so their mass fills the object's volume instead of forming a shell (\cref{fig:supp_object_gmm}). After fitting, we drop components holding less than 0.5\% of the mass and, in indoor scenes, components with a standard deviation below 1\,cm along two axes. Tabletop targets use up to 40 components without this size limit.

\clearpage   %
\makeatletter\global\@colroom\@colht\global\vsize\@colht\makeatother
\section{Architecture and Training Details}
\label{sec:supp_arch}

\subsection{Decoder Architecture Details}
\label{sec:supp_decoder}
\Cref{tab:supp_decoder} lists the hyperparameters of our decoder (\cref{sec:decoder}), with Gaussian standard deviations measured in patch widths at the Gaussian's depth. Our two-way blocks follow SAM~\cite{kirillov2023sam}, except that the memory holds the query tokens $Q'$ together with the vision tokens $V'$, both updated in each block, and that we use pre-normalization without re-adding positional encodings.

\begin{table}[h]
  \centering
  \small
  \begin{tabular}{@{}ll@{}}
    \toprule
    Two-way blocks $L$ & 3 \\
    Proposals $K$ & 4 \\
    Width $C'$ & 768 \\
    Attention heads & 8 \\
    MLP hidden width & 3072 \\
    MLP activation & GELU \\
    Patches per superpatch & $2 \times 2$ \\
    Depth bins $B$ & 4 \\
    Bin edges & $(0.25, 0.85, 1, 1.2, 2.5)\,d_i$ \\
    Smallest Gaussian std & 0.05 patch widths \\
    Largest Gaussian std & 8 patch widths \\
    Pi3X blocks for DeepStack & 9, 19, 27 \\
    \bottomrule
  \end{tabular}
  \caption{\textbf{Decoder hyperparameters.}}
  \label{tab:supp_decoder}
\end{table}

\subsection{Loss Implementation Details}
\label{sec:supp_loss_details}
The image and ray losses (\cref{eq:loss_2d,eq:loss_1d}) compare the ground truth $p$ and the prediction $\hat{p}_\theta$ after mapping both into view $n$ with $\pi_n$ or onto the ray of patch $\mathbf{p}_i$ with $\tau_i$. We define both operators here, along with the ray weights $w_n$ and the component limits that bound the memory of the three losses on many-view questions. Following \cref{sec:loss}, each operator maps $p$ with the dataset's camera of view $n$ and $\hat{p}_\theta$ with the GFM's estimated camera of view $n$, and we express every Gaussian $\mathcal{N}(\boldsymbol{\mu}_c, \boldsymbol{\Sigma}_c)$ of \cref{eq:gmm} in the frame of the camera at hand.

\myParagraph{Projection $\pi_n$} Since densities do not occlude, projecting them as they are would also count mass far behind the surface seen in view $n$, such as behind a wall or in a neighboring room. Let $\mathbf{u}_n(\mathbf{x}) \in \mathbb{R}^2$ be the projection of the point $\mathbf{x}$ into the image of view $n$. We restrict both densities to the depth range that the bins of view $n$ cover, from $0.25\,d$ to $2.5\,d$, where $d$ is the GFM depth at $\mathbf{u}_n(\mathbf{x})$. For the ground truth, we draw 3D samples $\mathbf{x} \sim p$ and project each one to $\mathbf{u}_n(\mathbf{x})$. We keep the samples that land inside the image and within the depth range, and their projections serve as the samples $\mathbf{u} \sim \pi_n(p)$ of \cref{eq:loss_2d}. For the prediction, we project each component with EWA splatting as in 3DGS~\cite{kerbl20233dgs},
\begin{equation}
  \boldsymbol{\mu}^{2D}_c = \mathbf{u}_n(\boldsymbol{\mu}_c), \qquad
  \boldsymbol{\Sigma}^{2D}_c = \mathbf{J}_c \boldsymbol{\Sigma}_c \mathbf{J}_c^{\top} + 0.3\, \mathbf{I}_2,
  \label{eq:supp_ewa}
\end{equation}
where $\mathbf{J}_c$ is the Jacobian of $\mathbf{u}_n$ at $\boldsymbol{\mu}_c$, and $0.3\,\mathbf{I}_2$, with $\mathbf{I}_2$ the $2 \times 2$ identity, is the screen-space dilation of the 3DGS rasterizer~\cite{kerbl20233dgs} in squared pixels. We keep the components whose footprint overlaps the image and whose center lies within the depth range, and renormalize their weights $\omega_c$, which gives $\pi_n(\hat{p}_\theta)$ as a 2D GMM. For 2D pointing labels, which carry no depth, the annotated points serve directly as the samples of $\pi_n(p)$ in their view, and only $\mathcal{L}_{2D}$ applies (\cref{sec:experimental_setup}). The expectation over $n$ in \cref{eq:loss_2d} runs over the views that keep at least one ground-truth sample.

\myParagraph{Ray slice $\tau_i$} Let $\mathbf{r}_i$ be the direction, with unit depth, of the ray through the shifted patch center $\mathbf{p}_i + \Delta\mathbf{p}_i$, and $W_i = [0.25\,d_i, 2.5\,d_i]$ the depth range of its bins. $\tau_i$ evaluates a density along the ray and normalizes it over $W_i$,
\begin{equation}
  \tau_i(p)[z] = \frac{p(z\, \mathbf{r}_i)}{\int_{W_i} p(z'\, \mathbf{r}_i)\, dz'}, \qquad z \in W_i,
  \label{eq:supp_ray_slice}
\end{equation}
and likewise for $\hat{p}_\theta$. For GMMs, this has a closed form, as a 3D Gaussian evaluated along a line is a scaled 1D Gaussian in $z$ (complete derivation in~\cite{moenneloccoz2024gaussianraytracing,condor2025dontsplat}),
\begin{equation}
  \begin{gathered}
    \mathcal{N}(z\, \mathbf{r}_i;\, \boldsymbol{\mu}_c, \boldsymbol{\Sigma}_c) = m_c\, \mathcal{N}\!\left(z;\, z^{*}_c, a_c^{-1}\right), \\
    a_c = \mathbf{r}_i^{\top} \boldsymbol{\Sigma}_c^{-1} \mathbf{r}_i, \quad
    z^{*}_c = \frac{\mathbf{r}_i^{\top} \boldsymbol{\Sigma}_c^{-1} \boldsymbol{\mu}_c}{a_c}, \\
    m_c =\sqrt{\frac{2\pi}{a_c}}\, \mathcal{N}(z^{*}_c \mathbf{r}_i;\, \boldsymbol{\mu}_c, \boldsymbol{\Sigma}_c),
  \end{gathered}
  \label{eq:supp_ray_gaussian}
\end{equation}
where $z^{*}_c$ is the depth of the point on the ray closest to $\boldsymbol{\mu}_c$ in Mahalanobis distance. Along the ray, a 3D GMM thus becomes a 1D GMM with weights $\omega_c m_c$. For the prediction, we use the components decoded in view $n$ from all of its patches. We detach the predicted ray offsets $\Delta\mathbf{p}_i$, so the ray loss moves each Gaussian only along its ray. Finally, to focus learning on more relevant rays, we weight rays by their ground-truth mass in $W_i$ ($w_n$ in \cref{eq:loss_1d}).

\myParagraph{Reducing memory with sampling and component limits} Each loss evaluates the predicted GMM at ground-truth samples, so its memory grows with the number of samples times the number of predicted components, which is largest for many-view questions. We therefore limit both. At every step, we draw $8192$ ground-truth samples per question for $\mathcal{L}_{3D}$, $2048$ per view for $\mathcal{L}_{2D}$, and $16$ per ray for $\mathcal{L}_{1D}$. $\mathcal{L}_{1D}$ supervises only the $256$ rays of each view with the most ground-truth mass in $W_i$. $\mathcal{L}_{3D}$ scores only the $1024N$ heaviest predicted components of a question with $N$ context views, $\mathcal{L}_{2D}$ the $4096$ heaviest in each view, and $\mathcal{L}_{1D}$ the $256$ with the most predicted mass along each supervised ray. So that mass left in the omitted components is still penalized, $\mathcal{L}_{3D}$ and $\mathcal{L}_{2D}$ normalize the weights before the selection, so the omitted components count as zero density at the samples. For $\mathcal{L}_{1D}$, $\tau_i$ renormalizes over the selected components, which hold the most mass in $W_i$.

\begin{figure*}[t]
  \centering
  \includegraphics[width=\textwidth]{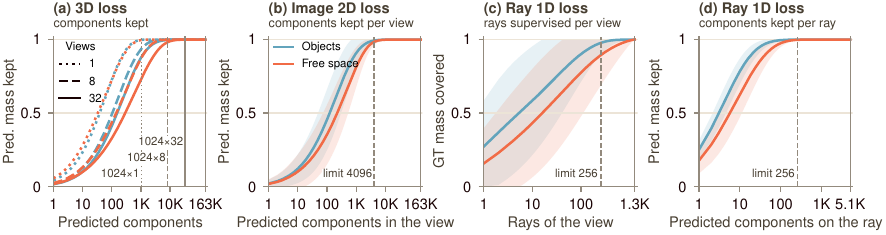}
  \caption{\textbf{Mass kept by the component limits.} Cumulative mass, heaviest first, of the predicted components of a question for the 3D loss (a), of the predicted components landing in a view for the image 2D loss (b), of the ground truth covered by the rays of a view for the ray 1D loss (c), and of the predicted components influencing a supervised ray (d), on validation questions with 1, 8, and 32 context views in (a) and 32 elsewhere. Curves are means over questions, views, or rays with one standard deviation shaded, dashed lines mark the limits (one per view count in (a)), and each axis ends at the total in our setting.}
  \label{fig:supp_component_limits}
\end{figure*}

\begin{figure*}[t]
  \centering
  \includegraphics[width=\textwidth]{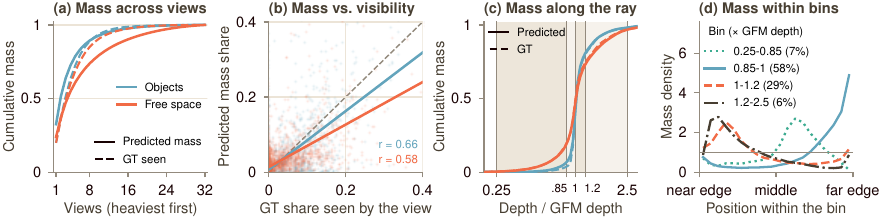}
  \caption{\textbf{Where the predicted mass goes.} (a) Cumulative mass over the views of a question, heaviest first, for the prediction and for the share of the ground truth each view sees. (b) Each view's share of the predicted mass against its share of the ground truth it sees, with least-squares lines, Pearson correlations $r$, and the dashed line of equal shares. (c) Cumulative mass over depth relative to the GFM depth of the ray, for the prediction and the ground truth, with our depth bins shaded. (d) Position of the predicted Gaussians within their depth bin, weighted by mass. Curves in (a) and (c) are means over questions. Objects in blue, free space in orange, 32 context views.}
  \label{fig:supp_mass_distribution}
\end{figure*}

\subsection{Training Details}
\label{sec:supp_training}
\Cref{tab:supp_training} lists our training hyperparameters, and \cref{tab:supp_view_packing} how every optimizer step packs questions with different numbers of views onto the 64 GPUs, with every question weighted equally in the loss.

\begin{table}[!htbp]
  \centering
  \small
  \begin{tabular}{@{}ll@{}}
    \toprule
    Optimizer & AdamW \\
    Learning rate & $10^{-4}$ \\
    Schedule & WSD-S \\
    Decayed learning rate & $10^{-5}$ \\
    Decay interval & every 5K steps \\
    Decay length & 10\% of steps so far \\
    Warmup & 375 steps \\
    Training steps & 25K \\
    Weight decay & 0 \\
    Gradient clipping & 5.0 \\
    Precision & bf16 \\
    LoRA rank & 32 \\
    LoRA alpha & 64 \\
    LoRA dropout & 0.05 \\
    Loss weights $\beta$ & 1 \\
    GPUs & 64 H200 \\
    Views per GPU & 32 \\
    \bottomrule
  \end{tabular}
  \caption{\textbf{Training hyperparameters.}}
  \label{tab:supp_training}
\end{table}

\begin{table}[!htbp]
  \centering
  \small
  \begin{tabular}{@{}ccc@{}}
    \toprule
    Views per question & GPUs & Questions per GPU \\
    \midrule
    1 & 2 & 28 \\
    4 & 1 & 8 \\
    8 & 1 & 4 \\
    16 & 2 & 2 \\
    32 & 58 & 1 \\
    \midrule
    Total & 64 & 130 \\
    \bottomrule
  \end{tabular}
  \caption{\textbf{View packing per optimizer step.}}
  \label{tab:supp_view_packing}
\end{table}

\subsection{Trained Model Mass Distribution}
\label{sec:supp_mass_distribution}
We study the distribution of probability mass of our predicted and GT GMMs to see if our component limits incur minimal approximation losses and how our bins capture GT or predicted masses (\cref{fig:supp_component_limits,fig:supp_mass_distribution}).

\myParagraph{Sparsity and component limits} Our component limits (\cref{sec:supp_loss_details}) are only safe if the mass of a prediction concentrates on few components, which is the case for \method. As \cref{fig:supp_component_limits}a shows, a 32-view question decodes about 163K components, yet on average 3.5\% of them hold 99\% of the mass. The decoded mass per view also follows how much of the GT target each view sees, with Pearson correlations of 0.66 for objects and 0.58 for free space between a view's share of the predicted mass and its share of the ground truth (\cref{fig:supp_mass_distribution}a,b). The limits thus keep nearly all of the mass they act on while bounding the memory of the losses (\cref{fig:supp_component_limits}a--d).

\myParagraph{Depth bins} The ground-truth and predicted mass distributions show that each depth bin does meaningful work. The tighter $0.85\,d_i$ and $1.2\,d_i$ bins hold 77\% of the object and 56\% of the free-space GT masses (\cref{fig:supp_mass_distribution}c). \Cref{fig:supp_mass_distribution}d shows that the predicted Gaussians in these bins are concentrated near the GFM depth. The outer bins hold 19\% of the free-space GT mass in front of the surface and 18 to 22\% of the GT mass behind it. Overall, \cref{fig:supp_mass_distribution}c shows that across all depths the predicted mass closely follows the ground truth.

\section{3D Free-Space Baseline Details}
\label{sec:supp_baselines}

\subsection{Frontier MLLMs}
We prompt GPT-6 Astra and Claude Opus 5.5 with all 32 views of a question, attached as numbered images, the image size and intrinsics, each camera's height above the floor and downward tilt, and the question, adding for observer-relative questions that the first image was taken from where the speaker stands. We found that allowing the models to predict in a gravity-aligned frame rather than camera frames greatly improved their results. Furthermore, since the cognitive science literature does not agree on a single convention or model for spatial regions, we control for convention differences by stating how the test set defines a region, from the 5\,cm cells of free space and surfaces to the extent of each relation and the effect of each modifier. The models answer with one or more 3D boxes, each in a gravity-aligned frame at the camera of an image of their choice. We turn a box with center $\boldsymbol{\mu}$, rotation $\mathbf{R}$, and side lengths $s_1, s_2, s_3$ into the Gaussian with the mean and covariance of a uniform density over the box,
\begin{equation}
  \mathcal{N}\big(\boldsymbol{\mu}, \boldsymbol{\Sigma}\big), \qquad
  \boldsymbol{\Sigma} = \tfrac{1}{12}\, \mathbf{R} \operatorname{diag}\!\big(s_1^2, s_2^2, s_3^2\big) \mathbf{R}^{\top},
  \label{eq:supp_box_gaussian}
\end{equation}
and weight the Gaussians of several boxes by the boxes' volumes $s_1 s_2 s_3$. Without tools, every tool is disabled. With tools, the models can also run code in a sandbox that holds the source code of \engkit and, for every view, the image with Pi3X's estimated depth and pose.

\subsection{Retraining an Object Referring Model for 3D Free Space}
Since existing object-referring models have not been trained to ground 3D free space, it is unsurprising that they fail to do so, which raises the question of whether this capability is simply a matter of training data. To answer it, we retrain GAP-MLLM~\cite{zhang2026gapmllm} on our data, as it is the strongest baseline whose architecture, predicting 3D boxes autoregressively, can ground free space. GAP-MLLM grounds in two passes. It first chooses the frame that best sees the target among 32 frames spread over the scene, then regresses a box in that frame's camera coordinates from the chosen frame and its neighbors in the sequence (this uses privileged additional sequence information).

We convert every \dataset question into both passes. To assign the chosen view for a question for the first-pass training, we project points sampled from the target into each frame and pick the frame with the most visible points. Observer-relative questions skip this pass and use the observer's view. For the second pass, we fit one oriented box to the target by minimizing the JSD between its moment-matched Gaussian (\cref{eq:supp_box_gaussian}) and the target with Adam, and express it in the chosen frame's camera coordinates.

Starting from the released stage-1 checkpoint, we train the second stage on GAP-MLLM's own training sets and ReferIt3D, mixed equally with \dataset, for a similar number of steps as \method. We keep its released settings except for a global batch of 64 and our WSD-S schedule. Scored through the moment-matched Gaussians of its boxes, retrained GAP-MLLM reaches only 40.3\% at JSD 0.6 against 65.9\% for \method, which highlights the importance of our architecture in obtaining the strong performance.

\begin{figure*}[t]
  \centering
  \includegraphics[width=0.9\textwidth]{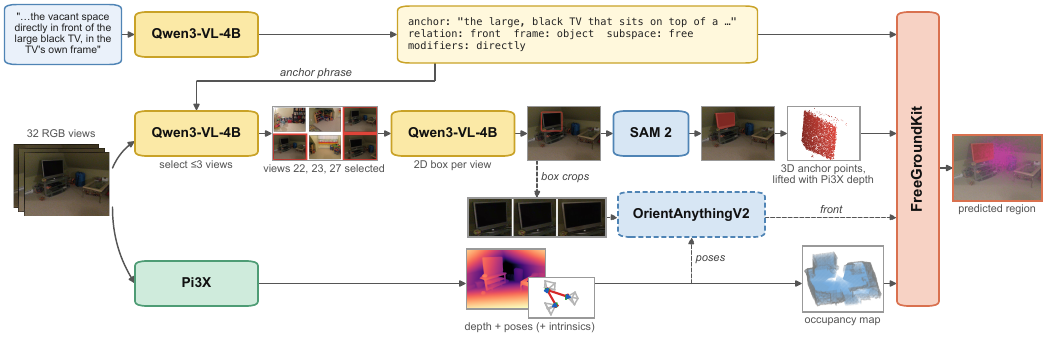}   %
  \caption{\textbf{\engpipe Design.} The \engpipe receives a prompt and 32 image frames. Prompts are decoded into JSON using Qwen3-VL-4B. Then, in a separate query, Qwen3-VL-4B conditions on these anchor object descriptions and the 32 frames to select the top 3 frames and draw boxes around the anchor object which SAM2 uses to generate object masks. Pi3X also receives the 32 frames and predicts depth, poses, and intrinsics, which are used to lift anchor object masks to 3D and find the front direction of the anchor if the question requires it. These are all passed to \engkit which produces an estimated region density.}
  \label{fig:freegroundkit_pipeline}
\end{figure*}

\subsection{FreeGroundKit Pipeline}
Since \dataset is generated by \engkit using privileged GT inputs, a natural question is whether a learned model is needed, or if \engkit, preceded by a pipeline to estimate inputs from off-the-shelf models, can be as competitive. To answer this, we designed \engpipe which receives a prompt and 32 frames, and uses Qwen3-VL-4B~\cite{bai2025qwen3vl}, Pi3X~\cite{wang2026pi3}, SAM2~\cite{ravi2025sam2}, and OrientAnythingV2 (OAV2)~\cite{wang2025orientanythingv2} to estimate a spatial relationship, modifiers, subspace, object or observer frame, a scene occupancy map, a point cloud for the prompted anchor(s), and an anchor orientation if asked about, and gives them to \engkit to generate a region. The pipeline begins by querying Qwen3-VL-4B with the prompt, which then parses the anchor and its class, plus a second anchor for the \emph{between} relation, the spatial relation, frame, subspace, and modifiers (\cref{fig:freegroundkit_pipeline}).  Separately, the 32 RGB frames are passed to Pi3X to generate depth maps, poses, and intrinsics for each frame. Then, these are back-projected and fused to form the estimated occupancy map. Following this, the anchor text along with all 32 RGB frames is given to another Qwen3-VL-4B query that asks for up to the 3 best views of the requested anchor. \engpipe then takes each view, uses Qwen3-VL-4B to draw boxes around the object, and sends these boxes to SAM 2 to generate object masks. These masks are eroded and, along with the estimated depth and pose from Pi3X, back-projected into 3D space to form the anchor point cloud. Lastly, if the prompt requested an object-intrinsic relation, \engpipe passes the images cropped around the boxed objects to OAV2. The resulting front directions are averaged across views to obtain the anchor's front. Finally, all the information is given to \engkit which generates a region which is placed into the scoring frame using a rigid transform from a single ground-truth pose of the image that sees the most predicted mass. This transformed region can then be scored normally using the evaluation protocol established in \testset.

\section{Additional Qualitative Results}
\label{sec:supp_qualitative}
\subsection{Comparison with Baselines}
\begin{figure*}[t]
  \centering
  \includegraphics[width=\textwidth]{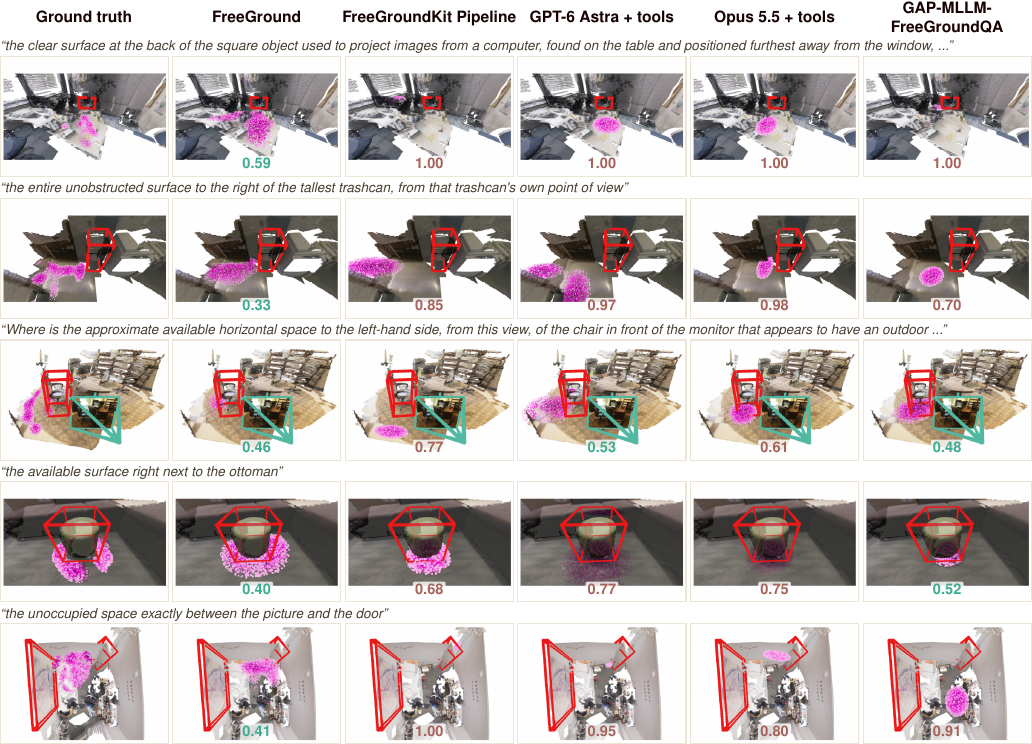}
  \caption{\textbf{Comparison with baselines.} Each row is one question from \testset, with the anchor in red, the density in magenta, and each prediction's JSD below it (lower is better).}
  \label{fig:supp_qualitative_baselines}
\end{figure*}

\Cref{fig:supp_qualitative_baselines} compares \method with the baselines on further questions from \testset.

\subsection{From Densities to Boxes and Points}
\begin{figure}[t]
  \centering
  \includegraphics[width=\linewidth]{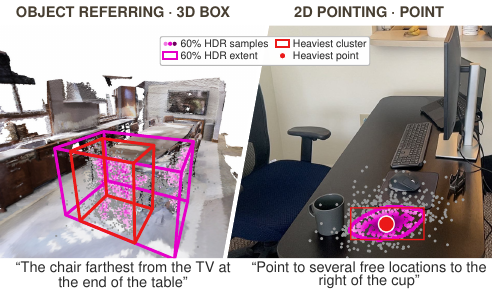}
  \caption{\textbf{From density to box or point.} For object referring, we answer with the box bounding the heaviest cluster of the 60\% HDR samples. For 2D pointing, we answer with the densest sample of the heaviest cluster, projected into the image, plus the second cluster's densest sample for RoboSpatial.}
  \label{fig:readouts}
\end{figure}

\Cref{fig:readouts} illustrates how we turn a predicted density into a 3D box for object referring and into a 2D point for 2D pointing, following the readouts in \cref{sec:results_objref,sec:results_2d_freespace}.

\subsection{Further Examples}
\begin{figure*}[p]
  \centering
  \includegraphics[width=\textwidth]{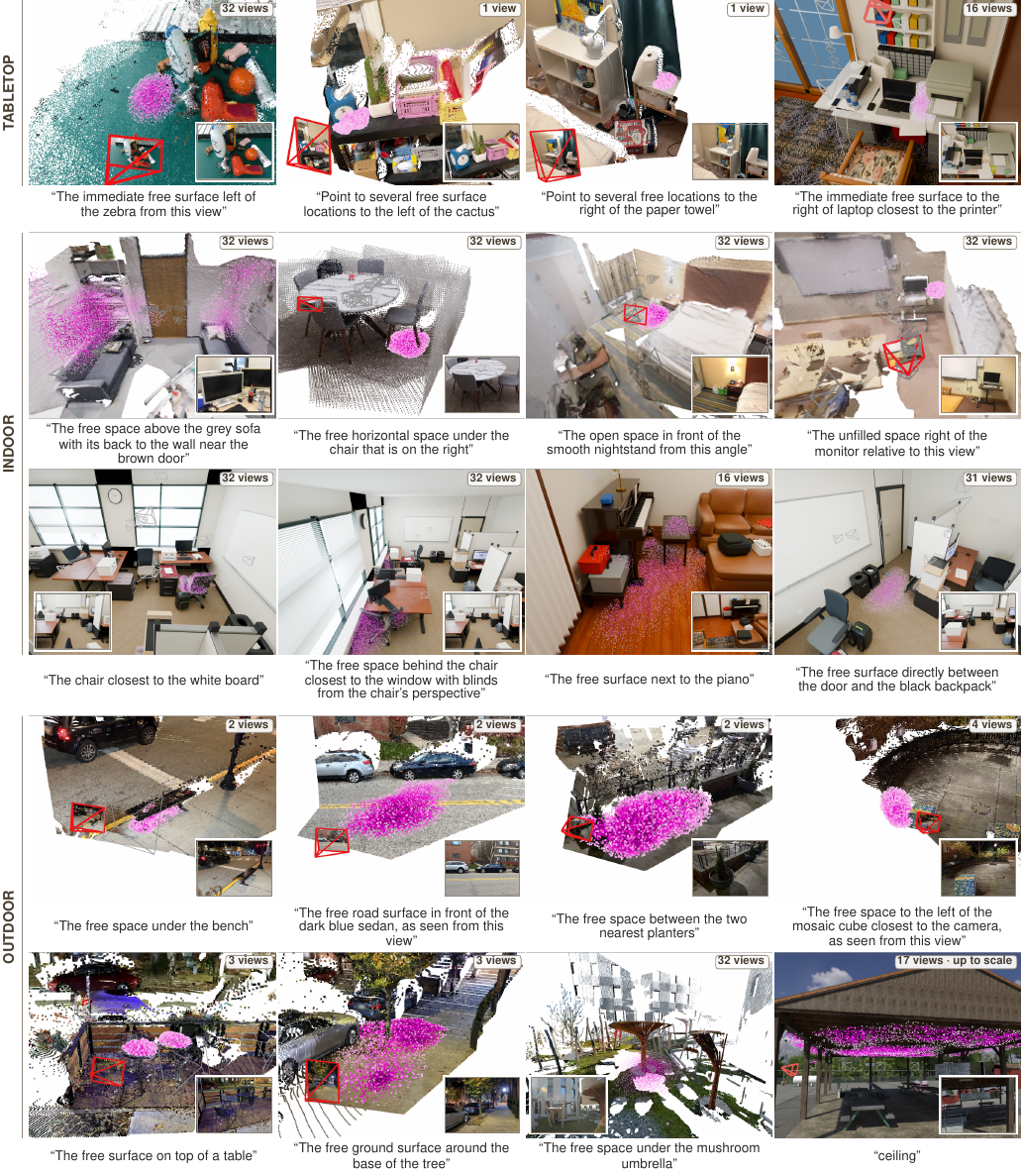}
  \caption{\textbf{Further \method predictions.} Each panel shows the predicted density in magenta, the observer camera, if any, in red, and context cameras in gray.}
  \label{fig:supp_qualitative_ours}
\end{figure*}

\Cref{fig:supp_qualitative_ours} shows further predictions of \method in never seen tabletop and indoor scenes, as well as zero-shot transfer to outdoor scenes in simulated or real environments. 

\ifarxiv
\clearpage %
\paperreferences
\fi

\end{document}